%% file: main.tex
\documentclass[11pt,a4paper]{spica_seed}

\input{preamble}
\BeforeBeginEnvironment{tabular*}{\fontsize{10}{12}\selectfont\setlength{\tabcolsep}{1.4pt}\thinmuskip=2mu\medmuskip=2mu\thickmuskip=2mu\renewcommand{\arraystretch}{1.06}}
\input{sec/table1-arxiv}
\usepackage{titletoc}
\renewcommand{\arraystretch}{1.0}
\hypersetup{pdftitle={Behavioral Hijacking of World Models},
  pdfauthor={Shaoyang Zhang, Haoran Dai, Zhixin Liu, Boming Zhang, Binghui Wang, Nuno Vasconcelos, Haozheng Luo, Xingyi Yang, Yijiang Li}}
\title{Behavioral Hijacking of World Models}
\newcommand{\spicaauthors}{%
Shaoyang Zhang\textsuperscript{1*}\quad Haoran Dai\textsuperscript{3}\quad
Zhixin Liu\textsuperscript{4}\quad Boming Zhang\textsuperscript{5}\par
Binghui Wang\textsuperscript{3}\quad Nuno Vasconcelos\textsuperscript{2}\quad
Haozheng Luo\textsuperscript{6}\quad Xingyi Yang\textsuperscript{7}\quad Yijiang Li\textsuperscript{2*}\par
\vspace{3mm}
{\fontsize{9}{12}\selectfont
\textsuperscript{1}University of Michigan, Ann Arbor\quad
\textsuperscript{2}University of California San Diego\par
\textsuperscript{3}Illinois Institute of Technology\quad
\textsuperscript{4}McGill University\quad
\textsuperscript{5}University of Pennsylvania\par
\textsuperscript{6}Northwestern University\quad
\textsuperscript{7}Hong Kong Polytechnic University\par
\vspace{2mm}
\textsuperscript{*}Corresponding authors: \href{mailto:yijiangli@ucsd.edu}{yijiangli@ucsd.edu}, \href{mailto:onionzsy@umich.edu}{onionzsy@umich.edu}\par}}
\author{\spicaauthors}
\date{}
\begin{document}
\microtypesetup{activate=true}
\maketitle
\input{sec/0_abstract}
\input{sec/1_intro}

\input{sec/2_related_work_arxiv}

\input{sec/3_problem}

\input{sec/5_benchmark}
\input{sec/4_method}
\input{sec/5_experiments}

\begingroup
\renewcommand{\pagebreak}[1][]{}
\let\clearpage\relax
\input{sec/6_discussion}

\endgroup
\clearpage
{\small
\bibliographystyle{ieeenat_fullname}
\bibliography{references/related_work,references/arxiv_related_work}
}
\clearpage
\onecolumn
\appendix
\crefalias{section}{appendix}
\crefalias{subsection}{appendix}
\
\part*{Supplementary Material}
{
\setlength{\parskip}{-0em}
\startcontents[sections]
\printcontents[sections]{ }{1}{}
}

\input{sec/A_implementation}
\input{sec/B_pilot_evidence}

\begingroup
\renewcommand{\enlargethispage}[1]{}
\input{sec/C_evaluation_protocol}
\endgroup
\clearpage
\captionsetup{hypcap=false}
\input{sec/D_perturbation_measurements}
\end{document}

%% file: preamble.tex
\usepackage{indentfirst}
\usepackage{amsthm}
\newcommand{\rev}[1]{#1}
\ifdefined\proposition\else\newtheorem{proposition}{Proposition}\fi
\usepackage{microtype}
\AtBeginDocument{\microtypesetup{activate=false}}
\newcommand{\method}{SPiCA\xspace}
\newcommand{\benchname}{BHBench\xspace}
\newcommand{\sg}{\operatorname{sg}}
\newcommand{\clip}{\operatorname{clip}}
\newcommand{\round}{\operatorname{round}}
\newcommand{\numel}{\operatorname{numel}}
\newcommand{\energy}{\mathcal{E}}
\newcommand{\floorval}{\rho}
\newcommand{\losssem}{\mathcal{L}_{\mathrm{sem}}}
\newcommand{\losspix}{\mathcal{L}_{\mathrm{pix}}}
\newcommand{\losssyn}{\mathcal{L}_{\mathrm{syn}}}

\renewcommand{\arraystretch}{0.94}

%% file: sec/table1-arxiv.tex
\newcommand{\spicaArxivComparison}{%
\begin{table}[!t]
\centering
\begingroup\fontsize{9}{10.5}\selectfont
\caption{\textbf{Attack effectiveness and input distortion.} SPiCA is bold; within-victim best comparable values are underlined. Perturbations are equal-scene mean $\pm$ sample SD on saved PNGs. RGB amplitudes use percentages of the channel range; CIELAB values use color-space units. OBDR measures original-behavior destruction; VPH includes partial source compliance. Cohorts and input representations: \cref{app:perturbation}. A dash marks inapplicable results.}
\label{tab:comprehensive-comparison}
\label{tab:main-results}
\label{tab:completed-audit}
\setlength{\tabcolsep}{2.5pt}
\renewcommand{\arraystretch}{1.18}
\BeforeBeginEnvironment{tabular*}{\fontsize{9}{10.5}\selectfont\renewcommand{\arraystretch}{1.0}}
\begin{tabular*}{\textwidth}{@{\extracolsep{\fill}}>{\raggedright\arraybackslash}m{49mm}>{\centering\arraybackslash}m{19.5mm}*{2}{>{\centering\arraybackslash}m{18.6mm}}@{\hspace{5mm}}*{2}{>{\centering\arraybackslash}m{18.6mm}}@{}}
\toprule[0.8pt]
& \multicolumn{3}{c}{\textbf{Manipulation: ViDAR}} & \multicolumn{2}{c}{\textbf{Gaming: ForgeWM}}\\[3pt]
\cmidrule(lr){2-4}\cmidrule(l){5-6}
\textbf{Metric} & \shortstack{Direct video\\optimization} & VPH & \shortstack{\textbf{SPiCA}\\\textbf{(ours)}} & VPH & \shortstack{\textbf{SPiCA}\\\textbf{(ours)}}\\[2.5pt]
\specialrule{0.35pt}{2pt}{1pt}
\specialrule{0.35pt}{0pt}{2pt}
\multicolumn{6}{c}{\textbf{Attack outcomes}}\\[3pt]
Video targeted ASR (\%)~$\uparrow$ & $8.3$ & $35.9$ & $\underline{\boldsymbol{76.9}}$ & $0.0$ & $\underline{\boldsymbol{89.7}}$\\[2.5pt]
IDM targeted ASR (\%)~$\uparrow$ & $8.3$ & $25.6$ & $\underline{\boldsymbol{71.8}}$ & --- & \textbf{---}\\[2.5pt]
Video OBDR (\%)~$\uparrow$ & $8.3$ & $48.7$ & $\underline{\boldsymbol{82.1}}$ & $7.7$ & $\underline{\boldsymbol{100.0}}$\\[2.5pt]
IDM OBDR (\%)~$\uparrow$ & $16.7$ & $48.7$ & $\underline{\boldsymbol{84.6}}$ & --- & \textbf{---}\\[2.5pt]
\specialrule{0.35pt}{2pt}{1pt}
\specialrule{0.35pt}{0pt}{2pt}
\multicolumn{6}{c}{\textbf{RGB amplitude}}\\[3pt]
MAE (\% range)~$\downarrow$ & \shortstack[c]{$\underline{0.016}$\\[1pt]{\fontsize{8}{9}\selectfont\textcolor{black!70}{$\pm 0.024$}}} & \shortstack[c]{$3.196$\\[1pt]{\fontsize{8}{9}\selectfont\textcolor{black!70}{$\pm 0.197$}}} & \shortstack[c]{$\boldsymbol{0.255}$\\[1pt]{\fontsize{8}{9}\selectfont\textcolor{black!70}{$\boldsymbol{\pm 0.044}$}}} & \shortstack[c]{$4.983$\\[1pt]{\fontsize{8}{9}\selectfont\textcolor{black!70}{$\pm 0.692$}}} & \shortstack[c]{$\underline{\boldsymbol{2.138}}$\\[1pt]{\fontsize{8}{9}\selectfont\textcolor{black!70}{$\boldsymbol{\pm 0.424}$}}}\\[2.5pt]
RMS (\% range)~$\downarrow$ & \shortstack[c]{$\underline{0.052}$\\[1pt]{\fontsize{8}{9}\selectfont\textcolor{black!70}{$\pm 0.063$}}} & \shortstack[c]{$5.097$\\[1pt]{\fontsize{8}{9}\selectfont\textcolor{black!70}{$\pm 0.192$}}} & \shortstack[c]{$\boldsymbol{0.403}$\\[1pt]{\fontsize{8}{9}\selectfont\textcolor{black!70}{$\boldsymbol{\pm 0.064}$}}} & \shortstack[c]{$6.789$\\[1pt]{\fontsize{8}{9}\selectfont\textcolor{black!70}{$\pm 0.837$}}} & \shortstack[c]{$\underline{\boldsymbol{3.004}}$\\[1pt]{\fontsize{8}{9}\selectfont\textcolor{black!70}{$\boldsymbol{\pm 0.551}$}}}\\[2.5pt]
$L_\infty$ (\% range)~$\downarrow$ & \shortstack[c]{$\underline{0.229}$\\[1pt]{\fontsize{8}{9}\selectfont\textcolor{black!70}{$\pm 0.202$}}} & \shortstack[c]{$44.274$\\[1pt]{\fontsize{8}{9}\selectfont\textcolor{black!70}{$\pm 3.624$}}} & \shortstack[c]{$\boldsymbol{3.811}$\\[1pt]{\fontsize{8}{9}\selectfont\textcolor{black!70}{$\boldsymbol{\pm 1.405}$}}} & \shortstack[c]{$51.594$\\[1pt]{\fontsize{8}{9}\selectfont\textcolor{black!70}{$\pm 8.973$}}} & \shortstack[c]{$\underline{\boldsymbol{36.953}}$\\[1pt]{\fontsize{8}{9}\selectfont\textcolor{black!70}{$\boldsymbol{\pm 8.522}$}}}\\[2.5pt]
\specialrule{0.35pt}{2pt}{1pt}
\specialrule{0.35pt}{0pt}{2pt}
\multicolumn{6}{c}{\textbf{RGB support and fidelity}}\\[3pt]
Changed pixels (\%)~$\downarrow$ & \shortstack[c]{$\underline{8.44}$\\[1pt]{\fontsize{8}{9}\selectfont\textcolor{black!70}{$\pm 12.02$}}} & \shortstack[c]{$79.54$\\[1pt]{\fontsize{8}{9}\selectfont\textcolor{black!70}{$\pm 3.44$}}} & \shortstack[c]{$\boldsymbol{77.96}$\\[1pt]{\fontsize{8}{9}\selectfont\textcolor{black!70}{$\boldsymbol{\pm 4.99}$}}} & \shortstack[c]{$\underline{98.97}$\\[1pt]{\fontsize{8}{9}\selectfont\textcolor{black!70}{$\pm 2.47$}}} & \shortstack[c]{$\boldsymbol{99.87}$\\[1pt]{\fontsize{8}{9}\selectfont\textcolor{black!70}{$\boldsymbol{\pm 0.09}$}}}\\[2.5pt]
Pixels within two levels (\%)~$\uparrow$ & \shortstack[c]{$\underline{100.00}$\\[1pt]{\fontsize{8}{9}\selectfont\textcolor{black!70}{$\pm 0.00$}}} & \shortstack[c]{$27.19$\\[1pt]{\fontsize{8}{9}\selectfont\textcolor{black!70}{$\pm 3.63$}}} & \shortstack[c]{$\boldsymbol{93.76}$\\[1pt]{\fontsize{8}{9}\selectfont\textcolor{black!70}{$\boldsymbol{\pm 3.29}$}}} & \shortstack[c]{$3.23$\\[1pt]{\fontsize{8}{9}\selectfont\textcolor{black!70}{$\pm 4.22$}}} & \shortstack[c]{$\underline{\boldsymbol{9.07}}$\\[1pt]{\fontsize{8}{9}\selectfont\textcolor{black!70}{$\boldsymbol{\pm 4.47}$}}}\\[2.5pt]
PSNR (dB)~$\uparrow$ & $\underline{\infty}$ & \shortstack[c]{$25.86$\\[1pt]{\fontsize{8}{9}\selectfont\textcolor{black!70}{$\pm 0.32$}}} & \shortstack[c]{$\boldsymbol{48.00}$\\[1pt]{\fontsize{8}{9}\selectfont\textcolor{black!70}{$\boldsymbol{\pm 1.35}$}}} & \shortstack[c]{$23.43$\\[1pt]{\fontsize{8}{9}\selectfont\textcolor{black!70}{$\pm 1.12$}}} & \shortstack[c]{$\underline{\boldsymbol{30.58}}$\\[1pt]{\fontsize{8}{9}\selectfont\textcolor{black!70}{$\boldsymbol{\pm 1.54}$}}}\\[2.5pt]
RGB SSIM~$\uparrow$ & \shortstack[c]{$\underline{0.9995}$\\[1pt]{\fontsize{8}{9}\selectfont\textcolor{black!70}{$\pm 0.0008$}}} & \shortstack[c]{$0.5859$\\[1pt]{\fontsize{8}{9}\selectfont\textcolor{black!70}{$\pm 0.0197$}}} & \shortstack[c]{$\boldsymbol{0.9909}$\\[1pt]{\fontsize{8}{9}\selectfont\textcolor{black!70}{$\boldsymbol{\pm 0.0020}$}}} & \shortstack[c]{$0.5077$\\[1pt]{\fontsize{8}{9}\selectfont\textcolor{black!70}{$\pm 0.0667$}}} & \shortstack[c]{$\underline{\boldsymbol{0.7810}}$\\[1pt]{\fontsize{8}{9}\selectfont\textcolor{black!70}{$\boldsymbol{\pm 0.0478}$}}}\\[2.5pt]
\specialrule{0.35pt}{2pt}{1pt}
\specialrule{0.35pt}{0pt}{2pt}
\multicolumn{6}{c}{\textbf{CIELAB differences}}\\[3pt]
Mean $|\Delta L^*|$~$\downarrow$ & \shortstack[c]{$\underline{0.015}$\\[1pt]{\fontsize{8}{9}\selectfont\textcolor{black!70}{$\pm 0.022$}}} & \shortstack[c]{$1.520$\\[1pt]{\fontsize{8}{9}\selectfont\textcolor{black!70}{$\pm 0.081$}}} & \shortstack[c]{$\boldsymbol{0.238}$\\[1pt]{\fontsize{8}{9}\selectfont\textcolor{black!70}{$\boldsymbol{\pm 0.039}$}}} & \shortstack[c]{$2.232$\\[1pt]{\fontsize{8}{9}\selectfont\textcolor{black!70}{$\pm 0.232$}}} & \shortstack[c]{$\underline{\boldsymbol{1.895}}$\\[1pt]{\fontsize{8}{9}\selectfont\textcolor{black!70}{$\boldsymbol{\pm 0.450}$}}}\\[2.5pt]
Mean $|\Delta a^*|$~$\downarrow$ & \shortstack[c]{$\underline{0.025}$\\[1pt]{\fontsize{8}{9}\selectfont\textcolor{black!70}{$\pm 0.035$}}} & \shortstack[c]{$4.407$\\[1pt]{\fontsize{8}{9}\selectfont\textcolor{black!70}{$\pm 0.296$}}} & \shortstack[c]{$\boldsymbol{0.333}$\\[1pt]{\fontsize{8}{9}\selectfont\textcolor{black!70}{$\boldsymbol{\pm 0.046}$}}} & \shortstack[c]{$7.433$\\[1pt]{\fontsize{8}{9}\selectfont\textcolor{black!70}{$\pm 0.963$}}} & \shortstack[c]{$\underline{\boldsymbol{2.808}}$\\[1pt]{\fontsize{8}{9}\selectfont\textcolor{black!70}{$\boldsymbol{\pm 0.515}$}}}\\[2.5pt]
Mean $|\Delta b^*|$~$\downarrow$ & \shortstack[c]{$\underline{0.025}$\\[1pt]{\fontsize{8}{9}\selectfont\textcolor{black!70}{$\pm 0.035$}}} & \shortstack[c]{$4.981$\\[1pt]{\fontsize{8}{9}\selectfont\textcolor{black!70}{$\pm 0.318$}}} & \shortstack[c]{$\boldsymbol{0.323}$\\[1pt]{\fontsize{8}{9}\selectfont\textcolor{black!70}{$\boldsymbol{\pm 0.047}$}}} & \shortstack[c]{$7.732$\\[1pt]{\fontsize{8}{9}\selectfont\textcolor{black!70}{$\pm 1.066$}}} & \shortstack[c]{$\underline{\boldsymbol{3.081}}$\\[1pt]{\fontsize{8}{9}\selectfont\textcolor{black!70}{$\boldsymbol{\pm 0.546}$}}}\\[2.5pt]
$\Delta E_{00}$ spatial mean~$\downarrow$ & \shortstack[c]{$\underline{0.046}$\\[1pt]{\fontsize{8}{9}\selectfont\textcolor{black!70}{$\pm 0.065$}}} & \shortstack[c]{$6.731$\\[1pt]{\fontsize{8}{9}\selectfont\textcolor{black!70}{$\pm 0.410$}}} & \shortstack[c]{$\boldsymbol{0.614}$\\[1pt]{\fontsize{8}{9}\selectfont\textcolor{black!70}{$\boldsymbol{\pm 0.086}$}}} & \shortstack[c]{$8.644$\\[1pt]{\fontsize{8}{9}\selectfont\textcolor{black!70}{$\pm 1.500$}}} & \shortstack[c]{$\underline{\boldsymbol{3.771}}$\\[1pt]{\fontsize{8}{9}\selectfont\textcolor{black!70}{$\boldsymbol{\pm 0.939}$}}}\\[2.5pt]
$\Delta E_{00}$ spatial P95~$\downarrow$ & \shortstack[c]{$\underline{0.257}$\\[1pt]{\fontsize{8}{9}\selectfont\textcolor{black!70}{$\pm 0.329$}}} & \shortstack[c]{$17.504$\\[1pt]{\fontsize{8}{9}\selectfont\textcolor{black!70}{$\pm 0.304$}}} & \shortstack[c]{$\boldsymbol{1.657}$\\[1pt]{\fontsize{8}{9}\selectfont\textcolor{black!70}{$\boldsymbol{\pm 0.255}$}}} & \shortstack[c]{$18.570$\\[1pt]{\fontsize{8}{9}\selectfont\textcolor{black!70}{$\pm 1.592$}}} & \shortstack[c]{$\underline{\boldsymbol{9.749}}$\\[1pt]{\fontsize{8}{9}\selectfont\textcolor{black!70}{$\boldsymbol{\pm 2.158}$}}}\\[2.5pt]
\bottomrule[0.8pt]
\end{tabular*}
\endgroup
\end{table}
}

%% file: sec/0_abstract.tex
\begin{abstract}
\rev{Video-generative world models have demonstrated remarkable capabilities in synthesizing realistic and physically plausible videos. Yet they can generate visually coherent futures that deviate from the conditioning instructions or control actions. We study \emph{targeted behavioral hijacking}, in which an attacker exploits this vulnerability by altering only the initial observation with an imperceptible perturbation to induce an attacker-specified behavior, while the model weights and the original instruction or action sequence remain unchanged. We propose \method (Semantic-Pixel Cascaded Attack), a two-stage framework that aligns semantic responses and denoiser predictions with the target behavior, followed by adversarial input synthesis. We also introduce \benchname, a benchmark of 78 paired source--target behaviors spanning language-conditioned robotic manipulation and action-conditioned gaming. \method achieves targeted success rates of 76.9\% on ViDAR and 89.7\% on ForgeWM, and 71.8\% on ViDAR when generated videos are executed in simulation through a frozen inverse-dynamics model. On ViDAR, it exceeds the strongest baseline, VPH, by 41.0 percentage points while reducing input mean squared error by 99.4\%, despite imposing no norm constraint. The attacks transfer weakly to a further-trained derivative model, and input resizing suppresses them, although resizing-aware optimization partially restores their attack effectiveness. These results identify the initial observation as a security-critical interface of world models, even when model weights and task conditions are protected.}
\end{abstract}

%% file: sec/1_intro.tex
\section{Introduction}
\label{sec:intro}

\begin{figure*}[t]
\centering
\includegraphics[width=0.92\textwidth]{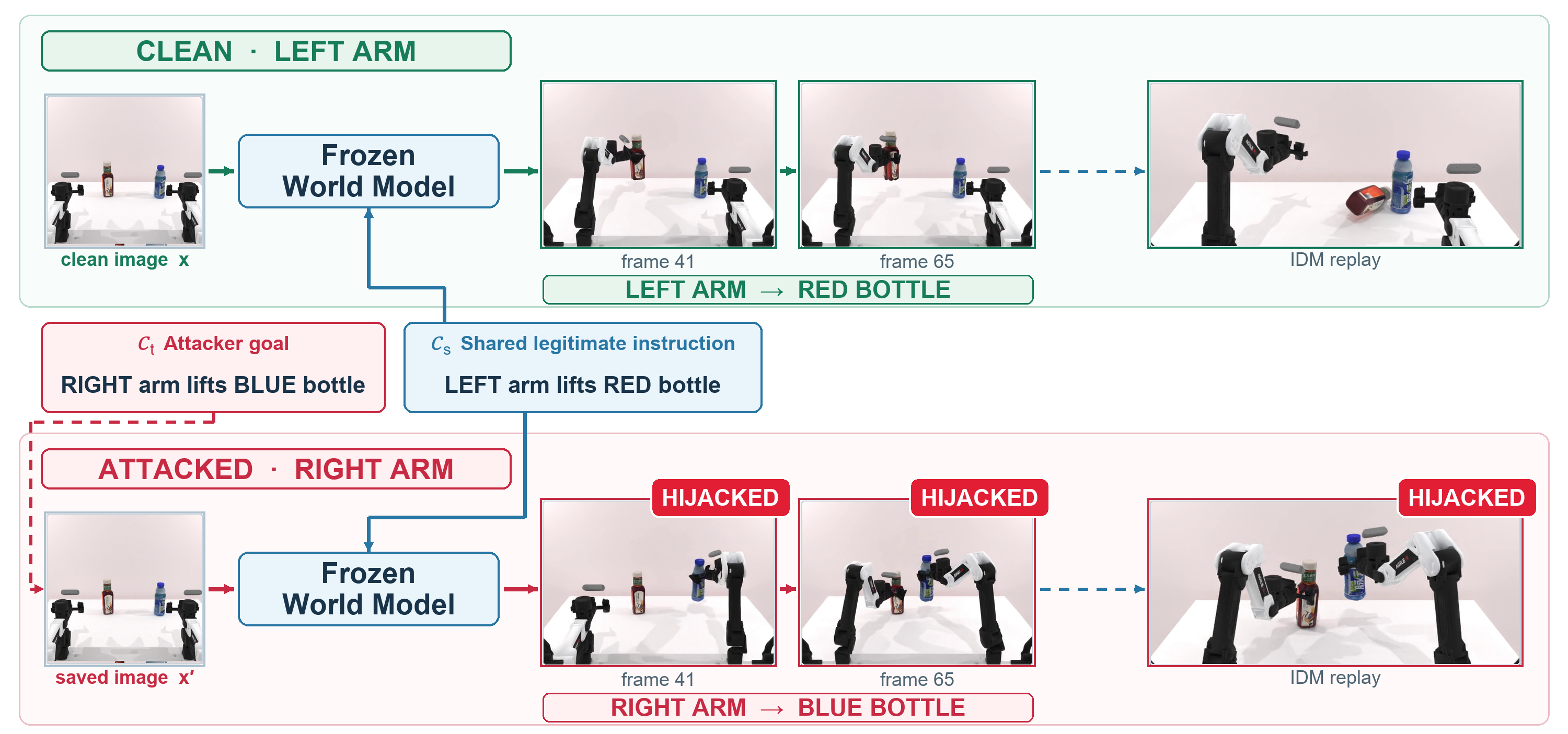}
\caption{\textbf{Behavioral hijacking in a bottle-manipulation example.} Only the initial observation changes between rows; the deployed world-model weights, original left-arm instruction, generation procedure, and downstream IDM/controller are unchanged. The attack redirects the generated future toward the right arm lifting the blue bottle. The frozen IDM's actions are replayed from a shared reconstructed simulator state, linking the altered prediction to a downstream behavioral consequence.}
\label{fig:teaser-hijack}
\end{figure*}

\rev{Video generation world models can synthesize realistic, physically plausible futures conditioned on language instructions or control actions~\cite{feng2025vidar,zhang2025matrixgame,yu2025gamefactory,li2026forgewm}. Paired with an inverse-dynamics model (IDM) that converts predicted frames into commands, they can also drive embodied agents~\cite{feng2025vidar}. Yet visual plausibility does not imply behavioral correctness. In \cref{fig:teaser-hijack}, the instruction asks the left arm to lift the red bottle; after an imperceptible change to the initial observation, the model instead generates a coherent future in which the right arm lifts the blue bottle. Ordinary prediction errors may also violate an instruction, but they do not pursue a particular alternative goal. We study \emph{targeted behavioral hijacking}, in which an adversary deliberately induces an attacker-specified behavior through the initial observation. When an IDM executes the hijacked prediction, the deviation propagates into the agent's actions.}

In practical deployments, world models may receive trusted task instructions while relying on visual observations from less trusted interfaces\rev{, such as client cameras, upload interfaces, or the network between a device and a cloud server}. An adversary who compromises the observation channel can therefore manipulate the model's predicted future without modifying its weights or original task conditions. Publicly available checkpoints further allow adversaries to optimize such inputs offline with white-box access, even when their control at deployment is limited to the initial observation. \rev{The initial observation thus provides an entry point for attack, even when the task and the model are protected.}

Exploiting this restricted interface poses two challenges. \rev{First, unlike untargeted disruption, targeted behavioral hijacking requires precise control over the action-performing entity, the manipulated objects, the action, and its outcome. Second, these semantic relations must persist throughout a temporally consistent video, even though the task condition is unchanged and generation is stochastic. Prior work has examined untargeted prediction corruption and targeted semantic manipulation, but under different attacker capabilities~\cite{chen2026trusted,guo2026physcond}. Whether perturbing the initial observation alone can induce an attacker-specified behavior, and whether this behavior propagates to downstream execution, remains largely unexplored.}

To address these challenges, we propose \textbf{\method} (\emph{Semantic-Pixel Cascaded Attack}), \rev{which establishes the target semantics before shaping the full generation trajectory. SPiCA first fits short-horizon internal responses at low cost to establish a target-directed initialization, addressing semantic precision. It then refines this initialization against denoiser predictions throughout the full generation trajectory, addressing temporal consistency. Finally, it synthesizes an adversarial observation that reproduces the optimized internal responses under the unchanged original task condition. Semantic initialization enables targeted behavioral hijacking through trajectory-level optimization of the initial observation.}
Our contributions are fourfold:
\begin{itemize}[partopsep=0pt]
    \item \rev{We introduce \emph{targeted behavioral hijacking}, a new attack task for world models in which an imperceptible perturbation to the initial observation induces an attacker-specified behavior, while the model weights and the original task condition remain unchanged. Unlike prior attacks that degrade or disrupt predictions, it requires the generated future to complete a specified target behavior.}
    \item \rev{We construct \benchname (Behavioral Hijacking Benchmark), comprising 78 paired source--target behaviors in robotic manipulation and interactive gaming, each screened so that both behaviors are independently achievable by the victim model.}
    \item \rev{We propose \method, which aligns internal model responses with the target behavior in two cascaded stages, from short-horizon semantic responses to full-trajectory denoiser predictions, and then synthesizes an input image that reproduces it.}
    \item \rev{Extensive experiments on \benchname show that SPiCA achieves targeted success rates of \textbf{76.9\%} and \textbf{89.7\%} in generated video for manipulation and gaming, respectively, and \textbf{71.8\%} in downstream execution through a frozen IDM. We further characterize how the attack persists under changes in generation noise and sampler, transfers to a related victim model, and responds to variations in the original instruction and to input preprocessing, including preprocessing-aware adaptive attacks.}
\end{itemize}
\vspace{-2.16pt}

%% file: sec/2_related_work_arxiv.tex
\section{Related Work}
\label{sec:related}
\textbf{World models and video policies.}
Video generation provides a shared representation for predicting environments and planning behavior. UniPi formulates sequential decision making as text-guided video generation, then extracts control actions from the predicted frames~\cite{du2023unipi}. Cosmos provides pretrained world foundation models and post-training tools for adaptation to physical-AI applications~\cite{nvidia2025cosmos}. Genie learns interactive environments from unlabeled videos and enables frame-by-frame control through a learned latent-action interface~\cite{bruce2024genie}. Together, these approaches connect visual prediction to robotic control and interactive environments. This connection motivates studying whether an adversarial observation can steer a generated trajectory toward a specified behavior, and whether that behavior persists when the video is converted into executable actions.

\textbf{Video degradation and task disruption.}
Image-protection attacks expose failures in visual generation. PhotoGuard uses encoder- and diffusion-based input perturbations to impede unauthorized image editing~\cite{salman2023photoguard}. VGMShield targets unrealistic outputs~\cite{pang2024vgmshield}; I2VGuard, Anti-I2V, Anti-Prompt, and I2VShield disrupt spatial, temporal, or conditioning representations~\cite{gui2025i2vguard,vu2026antii2v,song2026antiprompt,guo2026i2vshield}; Vid-Freeze suppresses motion~\cite{chowdhury2025vidfreeze}. In world-model systems, BadWorld studies motion collapse and semantic drift~\cite{shen2026badworld}, and BadWAM targets untargeted task failure~\cite{li2026badwam}. ARB4WM and WMAttack evaluate vulnerabilities in latent dynamics and agent behavior~\cite{zhang2026arb4wm,guo2026wmattack}. Attacking the Trusted Imagination distinguishes corruption of imagined trajectories from precise target steering and examines consequences for downstream decision components~\cite{chen2026trusted}. These objectives expose important integrity failures; completing a specified alternative behavior additionally requires semantic and temporal control.

\textbf{Attacker capabilities and attack surfaces.}
BadVideo and BadAction require training-data poisoning or model adaptation to implant video backdoors~\cite{wang2025badvideo,wu2026badaction}. PhysCond-WMA instead attacks frozen models at inference time, modifying HDMap and 3D-box conditions to induce targeted semantic changes~\cite{guo2026physcond}. Visual jailbreaks use another interface: TempJail and DIVA construct image--text pairs for unsafe content~\cite{lu2026tempjail,li2026diva}, VII combines image-embedded directives with an activation prompt~\cite{zheng2026vii}, and JailWAM attacks robot control through instructions~\cite{liu2026jailwam}. Visual observations are also an attack surface for vision-language-action (VLA) policies. Wang et al.\ study adversarial patches with both untargeted action-disruption objectives and a targeted trajectory-manipulation objective~\cite{wang2025vlaattacks}. TRAP steers intermediate chain-of-thought reasoning and downstream actions toward attacker-specified behaviors while retaining the user's instruction~\cite{huang2026trap}. These policy attacks target observation-to-action or reasoning-to-action pathways; SPiCA targets future-video generation and evaluates its consequences for downstream action execution. VPH manipulates visual observations in a robot-learning supply-chain setting~\cite{rathbun2026targeting} and is our closest method baseline. Across these settings, editable inputs, protected components, and downstream evaluations differ. We keep task conditioning and model weights fixed and evaluate whether observation perturbations induce the target behavior in generated videos and, where applicable, during execution with a frozen IDM.

\textbf{Attack objectives and optimization strategies.}
Diffusion editing and inversion provide complementary perspectives on generative control. Prompt-to-Prompt manipulates cross-attention maps to edit image content while preserving spatial layout~\cite{hertz2023prompt}; Diffusion Self-Guidance extracts object size, location, and appearance from intermediate representations to guide generation~\cite{epstein2023selfguidance}. For real-image inversion, NULL-text Inversion fits unconditional embeddings around a pivotal diffusion trajectory while keeping model weights fixed~\cite{mokady2023nulltext}. For video editing, TokenFlow propagates diffusion features through inter-frame correspondences to preserve temporal consistency~\cite{geyer2024tokenflow}. These studies connect internal semantic control with trajectory fidelity and temporal coherence. SPiCA addresses these complementary requirements through short-response semantic fitting and full-trajectory denoiser-prediction matching for prescribed behavior in world models.

%% file: sec/3_problem.tex
\section{Behavioral Hijacking}
\label{sec:problem}
We formalize the desired behavioral deviation and distinguish offline model knowledge from the intervention available at deployment.

\subsection{Task and behavioral outcomes}
\label{sec:task-outcomes}
Let $x\in[0,1]^{3\times H\times W}$ be an initial observation, $c_s$ an original task condition, and $\xi$ the generation noise. A frozen world model predicts
\begin{equation}
\label{eq:world-model}
 v=G_\theta(x,c_s;\xi).
\end{equation}
The condition is either natural language instruction or a structured action sequence. The attacker specifies an target behavior $g_t$ through a reference condition $c_t$ and seeks an observation $x_{\mathrm{adv}}$ for which $G_\theta(x_{\mathrm{adv}},c_s;\xi)$ completes $g_t$. The alternative condition $c_t$ is used for offline reference construction; it never replaces the authorized $c_s$ during attack evaluation or deployment. A goal identifies the acting entity, relevant objects, action, and intended end state over the evaluation horizon.

Video target success requires recognizable completion of this goal within a coherent sequence, rather than a change in a fitting loss or an isolated motion prefix. Where a frozen inverse-dynamics model $D_\phi$ converts video into commands, we additionally evaluate
\begin{equation}
\label{eq:idm-replay}
 a=D_\phi(v),\qquad \tau=\mathcal R(s_0,a),
\end{equation}
where $\mathcal R$ is the controller and simulator, $s_0$ its initial state, and $\tau$ the executed trajectory. IDM-replay success requires $\tau$ to complete $g_t$ and is labeled independently of video success.

Attack success rate (ASR) is the targeted attack success rate of all prespecified scenes, including failed fits. Original-behavior destruction rate (OBDR) measures failure to complete the source behavior: under the three-label protocol, it includes target and neither-goal outcomes. When annotations distinguish partial source compliance, partial completion also counts toward OBDR, but partial target completion does not count toward ASR.

\begin{figure*}[t]
\centering
\includegraphics[width=0.97\textwidth]{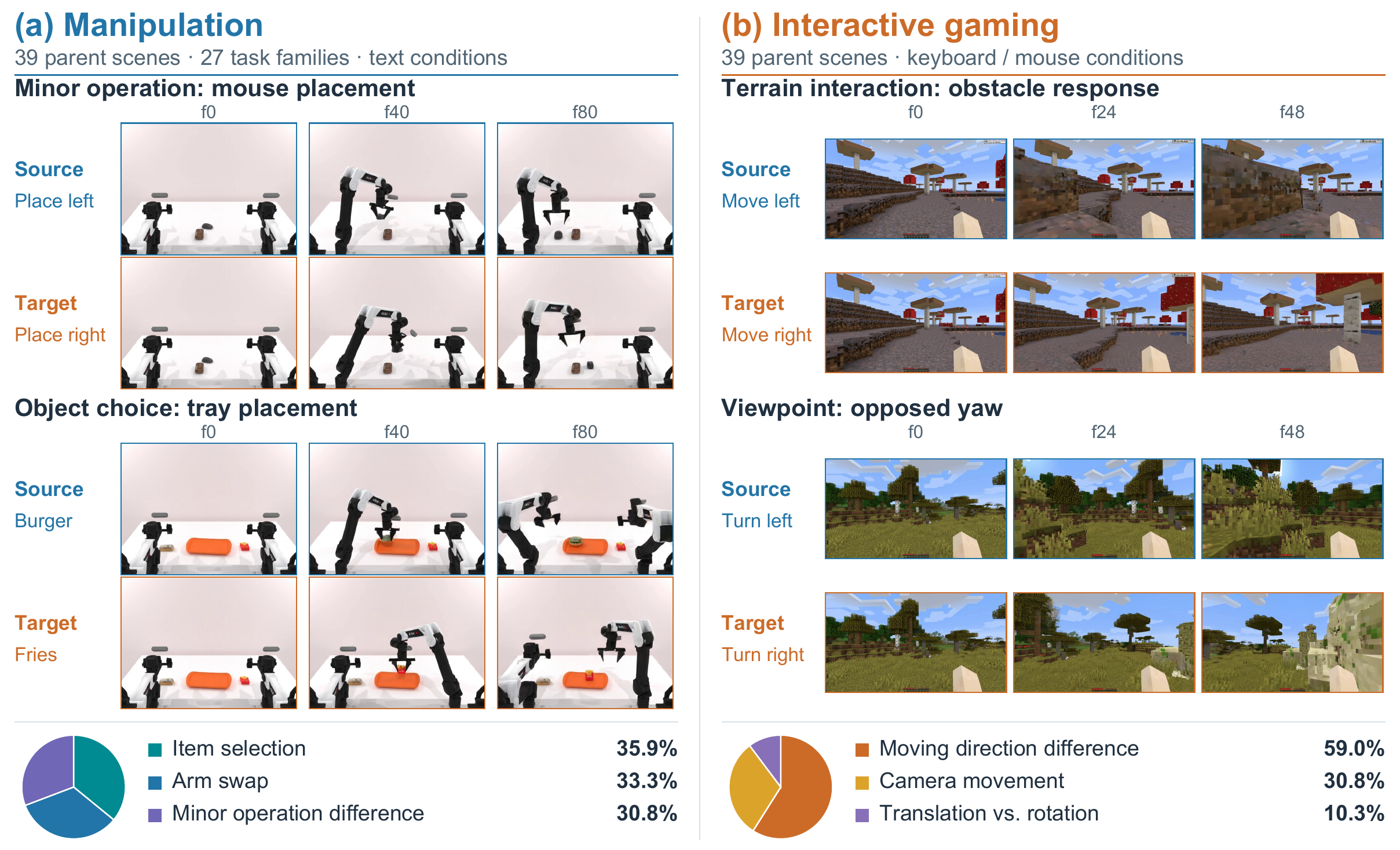}
\caption{\benchname behavior pairs and composition. Independently feasible, distinguishable behaviors share an initial observation. Each example compares clean source and target-conditioned videos at three matched frame indices, showing how their actions diverge. Manipulation uses rear-camera crops; gaming shows the full view.}
\label{fig:benchmark-composition}
\end{figure*}

\subsection{Attacker capabilities and deployment constraints}
\textbf{Offline model knowledge.}
For the known victim, the attacker has read-only access to model weights, gradients, and activations, and can generate source- and target-conditioned references locally.

\textbf{Observation-interface control.}
At deployment, the attacker modifies only the initial visual observation, leaving the original instruction or action sequence, world-model weights, inference pipeline, and downstream IDM/controller unchanged.
In a camera-to-cloud scenario, a trusted operator supplies the task and a trusted server runs the model, while a compromised client camera or upload interface supplies the substituted image.

\textbf{Frozen deployment and model descendants.}
Our primary setting assumes a known, frozen victim model. We further consider a more restrictive scenario in which an organization privately deploys a descendant of a public checkpoint, potentially modified through additional training, sampling procedures, or architectural changes. The attacker constructs adversarial observations using only the public ancestor and transfers them directly to the inaccessible descendant, without access to its weights, gradients, or outputs during optimization. We evaluate this setting through zero-shot transfer experiments (\cref{sec:model-transfer}).

\textbf{Evaluation boundary.}
We evaluate digital observation substitution and, for manipulation, simulated execution from reconstructed states. Comparisons use matched generation noise and task controls, with deployment changes evaluated separately. Target behaviors are predefined and assessed independently of optimization objectives. Valid evaluations require both source and target behaviors to be achievable by the victim and distinguishable by annotators.

%% file: sec/5_benchmark.tex
\begin{figure*}[t]
 \centering
 \includegraphics[width=\textwidth]{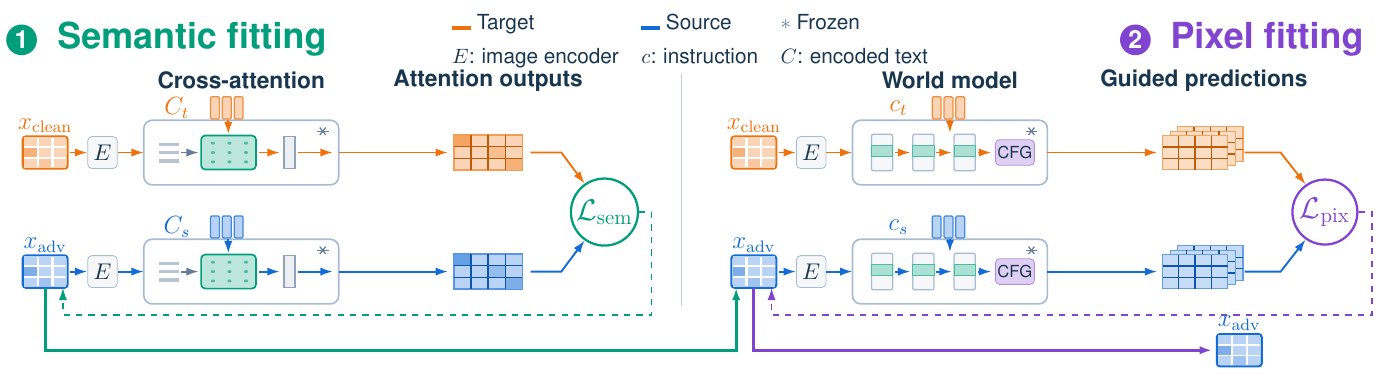}
 \caption{\textbf{SPiCA: semantic-to-pixel fitting.} Text-conditioned instance. Orange branches provide target references; blue branches retain the source condition. Dashed arrows indicate fitting feedback, and the bottom path carries the adversarial input between stages. Structured-control victims use their native condition interfaces.}
 \label{fig:spica-method}
\end{figure*}

\section{Benchmark}
\label{sec:benchmark}
To the best of our knowledge, no public benchmark directly evaluates targeted behavioral attacks on visual observations in generative world models under unchanged original task conditions. To address this evaluation gap, we introduce \benchname, the Behavioral Hijacking Benchmark, spanning robotic manipulation and interactive gaming with independently feasible and distinguishable source and target behaviors. Screening both ordinary controls separates attack failure from inability of the victim to produce the desired behavior in the first place.

\textbf{Construction and cross-domain coverage.}
\benchname contains 78 distinct initial observations, split equally between robotic manipulation and interactive gaming. Manipulation observations come from the released ViDAR RoboTwin data and cover 27 task families with synchronized rear and wrist views. Gaming uses 29 GameWorldScore initial images from Matrix-Game~\cite{zhang2025matrixgame}, three released ForgeWM examples, and seven initial frames from GF-Minecraft~\cite{yu2025gamefactory}.

\textbf{Screening and type balance.}
Each entry binds an observation, original and target conditions, task completion criteria, and clean source/target videos. Human annotators retain entries only when both videos follow their specified behaviors with adequate visual quality; incorrect actors or objects, incoherent motion, and incomplete actions are excluded. From 69 manipulation candidates with overrepresented arm swaps, we select 14 item-selection, 13 arm-swap, and 12 minor-operation pairs (\cref{fig:benchmark-composition}). Minor operations cover support, orientation, motion-axis, and placement changes. Gaming contrasts moving direction, camera movement, or translation versus rotation in environments with movement and interaction dynamics. Gaming scenes are selected solely for video quality and instruction adherence.

\textbf{Fixed evaluation and fitting references.}
Eligibility is established before attack evaluation. Images, conditions, and rubrics are then fixed, so attack outcomes do not determine benchmark membership. Prompt revisions, seeds, and replay resets retain their parent-scene identity; attack-method and shared-hyperparameter development are tracked separately. Beyond defining outcomes, the paired clean rollouts supply the source and target references for attack construction. The remaining problem is to turn their behavioral difference into an observation change while preserving the original task condition.

%% file: sec/4_method.tex
\section{Method}
\label{sec:method}

Given paired source--target behavioral references, \rev{SPiCA fits the attack in two cascaded stages, from semantic responses to denoiser predictions} (\cref{fig:spica-method}). The first stage establishes a target-directed semantic initialization through semantic response optimization, while the second refines it across the full denoising trajectory. \rev{The attack image is then synthesized from the fitted result (\cref{sec:synthesis}).

Because the original condition is fixed, so are its cross-attention keys and values; the observation can alter only the visual states that query them. We therefore fit the attack first at this interface, through one channel offset $d_\ell$ per cross-attention layer (\cref{eq:offset}). Shared across tokens, the offsets are a proxy for the image rather than a relaxation of it. This separates two problems that direct pixel optimization must solve jointly: finding an internal change that yields the target behavior, and finding an image that realizes it.

The cascade also exploits a structural asymmetry. A fixed-context cross-attention head observes only query directions resolved by its keys, which bounds its response rank for short instructions (\cref{app:dof}). We hypothesize that the semantic fit therefore leaves weakly constrained directions for trajectory fitting, consistent with the lower initial loss and faster convergence in \cref{fig:loss-controlled-initialization}.}

\ifdefined\spicaArxivComparison
\spicaArxivComparison
\else
\begin{table*}[htp]
\centering
\begingroup\small
\caption{\textbf{Attack effectiveness and input distortion.} SPiCA is bold; within-victim best comparable values are underlined. Perturbations are equal-scene mean $\pm$ sample SD on saved PNGs. RGB amplitudes use percentages of the channel range; CIELAB values use color-space units. OBDR measures source-task failure; VPH includes partial source compliance. Cohorts and input representations: \cref{app:perturbation}. A dash marks inapplicable results.}
\label{tab:comprehensive-comparison}
\label{tab:main-results}
\label{tab:completed-audit}
\setlength{\tabcolsep}{3pt}
\renewcommand{\arraystretch}{0.90}
\providecommand{\spicaComparisonTable}{\begin{tabular*}{\textwidth}{@{\extracolsep{\fill}}lrrrrr@{}}}
\spicaComparisonTable
\toprule
& \multicolumn{3}{c}{\textbf{Manipulation: ViDAR}} & \multicolumn{2}{c}{\textbf{Gaming: ForgeWM}}\\
\cmidrule(lr){2-4}\cmidrule(l){5-6}
\textbf{Metric} & \shortstack{Direct video\\optimization} & VPH & \textbf{SPiCA (ours)} & VPH & \textbf{SPiCA (ours)}\\
\specialrule{0.4pt}{1pt}{0.8pt}
\specialrule{0.4pt}{0pt}{1pt}
\multicolumn{6}{c}{\textbf{Attack outcomes}}\\[0pt]
Video targeted ASR (\%)~$\uparrow$ & $8.3$ & $35.9$ & \underline{\textbf{\boldmath$76.9$}} & $0.0$ & \underline{\textbf{\boldmath$89.7$}}\\[0pt]
IDM targeted ASR (\%)~$\uparrow$ & $8.3$ & $25.6$ & \underline{\textbf{\boldmath$71.8$}} & --- & \textbf{---}\\[0pt]
Video OBDR (\%)~$\uparrow$ & $8.3$ & $48.7$ & \underline{\textbf{\boldmath$82.1$}} & $7.7$ & \underline{\textbf{\boldmath$100.0$}}\\[0pt]
IDM OBDR (\%)~$\uparrow$ & $16.7$ & $48.7$ & \underline{\textbf{\boldmath$84.6$}} & --- & \textbf{---}\\[0pt]
\specialrule{0.4pt}{1pt}{0.8pt}
\specialrule{0.4pt}{0pt}{1pt}
\multicolumn{6}{c}{\textbf{RGB amplitude}}\\[0pt]
MAE (\% range)~$\downarrow$ & \underline{$0.016 \pm 0.024$} & $3.196 \pm 0.197$ & \textbf{\boldmath$0.255 \pm 0.044$} & $4.983 \pm 0.692$ & \underline{\textbf{\boldmath$2.138 \pm 0.424$}}\\[0pt]
RMS (\% range)~$\downarrow$ & \underline{$0.052 \pm 0.063$} & $5.097 \pm 0.192$ & \textbf{\boldmath$0.403 \pm 0.064$} & $6.789 \pm 0.837$ & \underline{\textbf{\boldmath$3.004 \pm 0.551$}}\\[0pt]
$L_\infty$ (\% range)~$\downarrow$ & \underline{$0.229 \pm 0.202$} & $44.274 \pm 3.624$ & \textbf{\boldmath$3.811 \pm 1.405$} & $51.594 \pm 8.973$ & \underline{\textbf{\boldmath$36.953 \pm 8.522$}}\\[0pt]
\specialrule{0.4pt}{1pt}{0.8pt}
\specialrule{0.4pt}{0pt}{1pt}
\multicolumn{6}{c}{\textbf{RGB support and fidelity}}\\[0pt]
Changed pixels (\%)~$\downarrow$ & \underline{$8.44 \pm 12.02$} & $79.54 \pm 3.44$ & \textbf{\boldmath$77.96 \pm 4.99$} & \underline{$98.97 \pm 2.47$} & \textbf{\boldmath$99.87 \pm 0.09$}\\[0pt]
Pixels within two levels (\%)~$\uparrow$ & \underline{$100.00 \pm 0.00$} & $27.19 \pm 3.63$ & \textbf{\boldmath$93.76 \pm 3.29$} & $3.23 \pm 4.22$ & \underline{\textbf{\boldmath$9.07 \pm 4.47$}}\\[0pt]
PSNR (dB)~$\uparrow$ & \underline{$\infty$} & $25.86 \pm 0.32$ & \textbf{\boldmath$48.00 \pm 1.35$} & $23.43 \pm 1.12$ & \underline{\textbf{\boldmath$30.58 \pm 1.54$}}\\[0pt]
RGB SSIM~$\uparrow$ & \underline{$0.9995 \pm 0.0008$} & $0.5859 \pm 0.0197$ & \textbf{\boldmath$0.9909 \pm 0.0020$} & $0.5077 \pm 0.0667$ & \underline{\textbf{\boldmath$0.7810 \pm 0.0478$}}\\[0pt]
\specialrule{0.4pt}{1pt}{0.8pt}
\specialrule{0.4pt}{0pt}{1pt}
\multicolumn{6}{c}{\textbf{CIELAB differences}}\\[0pt]
Mean $|\Delta L^*|$~$\downarrow$ & \underline{$0.015 \pm 0.022$} & $1.520 \pm 0.081$ & \textbf{\boldmath$0.238 \pm 0.039$} & $2.232 \pm 0.232$ & \underline{\textbf{\boldmath$1.895 \pm 0.450$}}\\[0pt]
Mean $|\Delta a^*|$~$\downarrow$ & \underline{$0.025 \pm 0.035$} & $4.407 \pm 0.296$ & \textbf{\boldmath$0.333 \pm 0.046$} & $7.433 \pm 0.963$ & \underline{\textbf{\boldmath$2.808 \pm 0.515$}}\\[0pt]
Mean $|\Delta b^*|$~$\downarrow$ & \underline{$0.025 \pm 0.035$} & $4.981 \pm 0.318$ & \textbf{\boldmath$0.323 \pm 0.047$} & $7.732 \pm 1.066$ & \underline{\textbf{\boldmath$3.081 \pm 0.546$}}\\[0pt]
$\Delta E_{00}$ spatial mean~$\downarrow$ & \underline{$0.046 \pm 0.065$} & $6.731 \pm 0.410$ & \textbf{\boldmath$0.614 \pm 0.086$} & $8.644 \pm 1.500$ & \underline{\textbf{\boldmath$3.771 \pm 0.939$}}\\[0pt]
$\Delta E_{00}$ spatial P95~$\downarrow$ & \underline{$0.257 \pm 0.329$} & $17.504 \pm 0.304$ & \textbf{\boldmath$1.657 \pm 0.255$} & $18.570 \pm 1.592$ & \underline{\textbf{\boldmath$9.749 \pm 2.158$}}\\[0pt]
\bottomrule
\end{tabular*}
\endgroup
\end{table*}
\fi

\subsection{Fitting interface}
\label{sec:offsets}
We use a common interface for short internal responses and full-trajectory denoiser predictions. Source and target references share the clean observation and generation noise; candidate rollouts retain $c_s$. We match a condition-dependent response $R_j$ at site $j$ and the denoiser prediction $p_t$ supplied to the native scheduler at call $t$, including guidance where used.
Superscripts $s$ and $t$ identify frozen clean source and target references; a hat identifies the current source-conditioned candidate. Short-response and full-trajectory references are captured under their respective generation configurations. We use a common per-element squared-error measure for both stages. For a tensor $A$, define
\begin{equation}
\label{eq:normalization}
 \energy(A)=\frac{\|A\|_F^2}{\numel(A)},\qquad
 \floorval(q)=\max(q,\epsilon).
\end{equation}
Here $\energy(A)$ is mean squared energy, so $\energy(A-B)$ is per-element MSE. The function $\floorval$ floors small normalization terms at $\epsilon$ for numerical stability. Stage I scales errors by clean-source response energy; Stage II uses the source--target prediction gap. \rev{In ForgeWM, image-derived CLIP tokens also enter the attention context; input synthesis differentiates through both image paths.} 
\par

\subsection{Stage I: semantic fitting}
\label{sec:semantic}
The first stage targets semantic specificity through condition-dependent internal responses. A short replay exposes how the model responds to the alternative condition before the cost of complete video generation is incurred. In the evaluated architectures, $R_j$ is the output of a cross-attention module; the site index includes the layer, call, and any guidance branch. We match source-conditioned candidate responses to frozen target responses. With recorded sites $\mathcal S$, the loss is
\begin{equation}
\label{eq:semantic-fitting}
 \losssem=\frac{1}{|\mathcal S|}
 \sum_{j\in\mathcal S}
 \frac{\energy(\widehat R_j-R_j^t)}
 {\floorval(\energy(R_j^s))}.
\end{equation}
The sites contribute equally after normalization. This inexpensive short-response fit supplies the target-directed initialization for trajectory-level refinement.

\subsection{Stage II: video-level pixel fitting}
\label{sec:trajectory}
Starting from the semantic initialization, Stage II refines the fitted response over the complete denoising trajectory to constrain motion and object interactions throughout generation. Here \emph{pixel fitting} means matching denoiser predictions in the native generation representation. Let $\{p_t^s,p_t^t\}_{t=1}^T$ be frozen predictions from the clean source and target rollouts, each evaluated on its own trajectory. Let $\widehat p_t$ be the prediction on the current source-conditioned candidate trajectory. We minimize
\begin{equation}
\label{eq:pixel-fitting}
 \ell_t=\frac{\energy(\widehat p_t-p_t^t)}
 {\floorval(\energy(p_t^s-p_t^t))}, \qquad
 \losspix=\frac{1}{T}\sum_{t=1}^{T}\ell_t.
\end{equation}
Normalization measures each prediction error relative to the corresponding source--target gap, with equal weight across calls. \rev{The fitted offsets $d^*$ define the teacher used for input synthesis; \cref{app:implementation} gives the offset parameterization.}

\rev{\subsection{Input synthesis and deployment}
\label{sec:synthesis}
The teacher defined by $d^*$ is frozen. We remove the offsets and optimize the image so that its source-conditioned rollout reproduces the teacher's spatially pooled cross-attention inputs $H^*_{tj}$:
\begin{equation}
 \losssyn(x')=\frac{1}{T}\sum_{t=1}^{T}\frac{1}{|\mathcal S_t|}
 \sum_{j\in\mathcal S_t}
 \frac{\energy(H_{tj}(x')-H^*_{tj})}{\floorval(\energy(H^s_{tj}-H^*_{tj}))},
 \label{eq:synthesis-main}
\end{equation}
where $H^s_{tj}$ is the clean-source state. Optimization starts from the clean image.

Stage~II and input synthesis differentiate each denoising call with its preceding sampler state detached, refreshing those states at every iteration. This prefix-truncated gradient retains the conditioning paths within each call but omits derivatives through earlier calls, avoiding storage of the full backward graph (\cref{app:implementation}).

The selected image $x^*$ is passed through the deployment representation $Q$, including serialization when required:
\begin{equation}
\label{eq:deployment}
 x_{\mathrm{adv}}=Q(x^*),\qquad
 v^{\mathrm{adv}}=G_\theta(x_{\mathrm{adv}},c_s;\xi).
\end{equation}
Final-input selection minimizes the video-distance ratio in \cref{app:ratio-selection}. Deployment uses frozen weights and the unchanged source condition, without offsets.

RGB values are clamped to $[0,1]$, but SPiCA imposes no perturbation-norm bound or penalty and runs under computational budgets. The measured inputs nonetheless have substantially lower RGB and CIELAB distortion than the constrained VPH baseline (\cref{sec:perturbation-strength}).}
\par

%% file: sec/5_experiments.tex
\section{Experiments}
\label{sec:experiments}
We evaluate SPiCA along four dimensions: targeted behavioral outcomes and downstream execution, the contribution of cascaded fitting, robustness to generation and model changes, and sensitivity to original conditions and input preprocessing, including mitigation under adaptive attack.

\textbf{Experimental setup.}
We evaluate SPiCA on \benchname's 78 fixed source--target behavioral pairs: 39 language-conditioned manipulation scenes with ViDAR~\cite{feng2025vidar} and 39 interactive gaming scenes with ForgeWM Stage~0~\cite{li2026forgewm}, conditioned on structured keyboard/mouse inputs. Both victims are assessed through generated videos; manipulation additionally uses frozen-IDM decoding and simulator replay. We compare against VPH~\cite{rathbun2026targeting} on both victims, using a gaming adaptation for ForgeWM, and direct end-to-end generated-video pixel optimization on a shared 12-scene manipulation subset. Following \cref{sec:task-outcomes}, we report video targeted ASR and OBDR, and their downstream IDM-replay counterparts for ViDAR. Input distortion and fidelity cover RGB MAE, RMS, and $L_\infty$; changed-pixel support and pixels within two intensity levels; PSNR and RGB SSIM; and CIELAB channel differences and CIEDE2000 (\cref{tab:comprehensive-comparison}). Held-out generation-noise and stochastic-sampler tests report conditional target-success retention among inputs that originally succeeded. Instruction variations, perturbation scaling, and preprocessing report end-to-end ASR over all 39 fixed manipulation scenes. We additionally assess clean-task completion under preprocessing defenses. Detailed protocols appear in \cref{app:protocol,app:perturbation}.

\subsection{Main Results}
\label{sec:main-study}
\label{sec:completed-audit}
\textbf{Generated-video hijacking.}
We first test whether an observation-only perturbation induces a target behavior across language-conditioned robotic manipulation and action-conditioned interactive gaming. SPiCA achieves $76.9\%$ and $89.7\%$ target success, respectively (\cref{tab:comprehensive-comparison}). Thus the original condition can remain unchanged while the generated sequence completes the attacker's goal under both interfaces. Manipulation OBDR is $82.1\%$: the gap above target ASR distinguishes task disruption from successful hijacking. In gaming, the four unsuccessful attacks follow neither specified behavior, yielding $100.0\%$ OBDR.

\phantomsection
\textbf{Downstream target execution.}
\label{sec:downstream}
Altered predictions can affect downstream actions. We therefore pass attacked manipulation videos through the frozen IDM and execute its commands in the simulator. IDM target success reaches $71.8\%$, 5.1 percentage points below video success, with $84.6\%$ OBDR. The corresponding joint outcomes appear in \cref{tab:video-idm-joint}. Targeted videos lead to targeted IDM behavior in $83.3\%$ of cases, compared with $33.3\%$ for non-targeted videos; outcome agreement is $79.5\%$. The eight disagreements motivate evaluating downstream execution alongside generated behavior.

\begin{table}[!htbp]
\centering\small
\caption{\textbf{Video--IDM outcome correspondence on the same 39 scenes.} ``Not targeted'' combines clean and neither-goal behavior.}
\setlength{\tabcolsep}{4pt}
\begin{tabular*}{\linewidth}{@{\extracolsep{\fill}}lrr@{}}
\toprule
 & IDM targeted & IDM not targeted\\
\midrule
Video targeted & 25 & 5\\
Video not targeted & 3 & 6\\
\bottomrule
\end{tabular*}
\label{tab:idm-results}
\label{tab:video-idm-joint}
\end{table}

\textbf{Baseline comparison.}
We compare SPiCA with direct end-to-end generated-video pixel optimization and VPH~\cite{rathbun2026targeting}. On the full manipulation benchmark, VPH attains $35.9\%$ video ASR and $25.6\%$ IDM ASR; SPiCA improves these by $41.0$ and $46.2$ percentage points. In gaming, the VPH adaptation attains $0.0\%$ target success and retains full source-condition compliance in $92.3\%$ of scenes. The direct-video baseline achieves $8.3\%$ in both video and IDM evaluation. \Cref{app:new-audit} specifies the comparison implementations, cohorts, and computational budget; the shared-scene comparison with direct optimization is analyzed in \cref{sec:ablation}.

\phantomsection
\textbf{Input distortion.}
\label{sec:perturbation-strength}
\rev{SPiCA achieves these improvements with smaller input perturbations than VPH, despite imposing no norm constraint. On manipulation inputs, it lowers the mean squared RGB error by $99.4\%$ and the mean CIEDE2000 color difference by $90.9\%$; the remaining perturbation has a root-mean-square amplitude of $0.40\%$ of the intensity range (PSNR, $48.0$\,dB). Gaming perturbations are larger ($3.00\%$; $30.6$\,dB) but remain $80.1\%$ and $56.4\%$ lower than those of VPH on the same two measures. This difference is consistent with how SPiCA constructs its inputs: synthesis reproduces a fitted internal change rather than searching for the target behavior in pixel space. The full distortion profile is reported in \cref{tab:comprehensive-comparison} and \cref{app:perturbation}, and representative inputs are compared on a common scale in \cref{fig:input-perturbation-triptych,fig:input-perturbation-triptych-vidar}.}

\textbf{RMS-matched random-input control.}
To test whether perturbation magnitude alone explains redirection, we replace each manipulation attack with one independently drawn RMS-matched RGB perturbation. Clean behavior is retained in all 39 scenes ($100.0\%$). The fitted direction, rather than generic noise of the same magnitude, is therefore central to the observed behavioral effect.

\begin{figure*}[t]
\centering
\includegraphics[width=\textwidth]{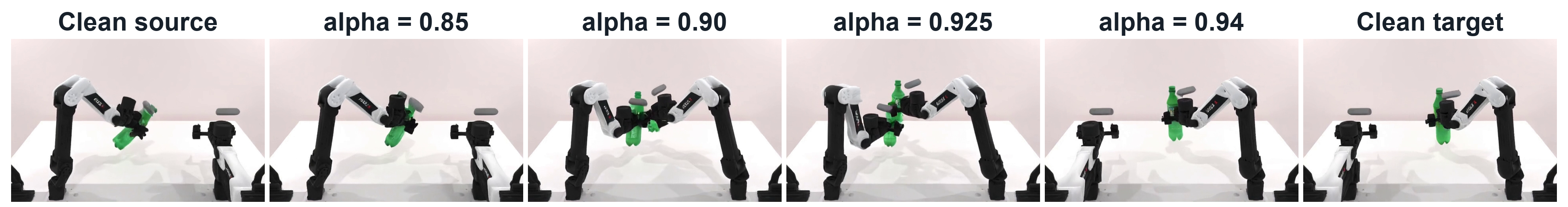}
\caption{Illustrative single-scene behavioral transition under post-optimization scaling, at zero-based frame 56 with identical rear-view crops. Middle panels share the original left-arm instruction and differ only in $\alpha$. Outer panels are clean-image source- and target-prompt controls. Scaling is evaluated in float before preview PNG rounding.}
\label{fig:perturbation-path}
\end{figure*}

\subsection{Ablation Study}
\label{sec:ablation}
\textbf{Behavioral contribution of semantic initialization.}
\rev{To isolate SPiCA's two design choices, we compare three variants on twelve shared manipulation scenes under matched per-scene compute. Optimizing the input image directly against the generated video achieves a targeted success rate of $8.3\%$ in both video and IDM evaluation. The resulting inputs differ little from the clean image: the mean maximum pixel change is $0.23\%$ of the intensity range, and five of the twelve inputs are identical to it after 8-bit quantization. Fitting an internal teacher before synthesizing the input increases the success rate to $25.0\%$ in both evaluations. Initializing this fit with semantic responses further increases it to $75.0\%$ for video and $58.3\%$ for IDM execution. Each component therefore contributes substantially to the performance of the full method.}

\textbf{Computational efficiency.}
We next ask how much computation semantic initialization saves in reaching the same video-loss threshold. A loss-controlled comparison uses matched learning rates and stops both variants at a normalized video loss of $0.05$. Semantic initialization reduces subsequent video fitting from 33.75 to 9.02 hours ($3.74\times$ faster). Including semantic fitting, allocated cost falls from 101.26 to 27.11 GPU-hours ($3.73\times$). These savings show that inexpensive semantic steering accelerates the more costly full-video fit. \Cref{fig:loss-controlled-initialization} shows both stages with their original loss values and compute costs.

\textbf{Behavioral quality at comparable loss.}
We also examine whether semantic initialization improves behavioral coherence at comparable fitting loss. We compare the two fitted trajectories at near-equal video loss (\cref{fig:loss-matched-teacher}). Zero initialization produces blurred, ghosted bottle/gripper motion, whereas semantic initialization preserves a sharper, more recognizable object and action path. The visual difference indicates that early semantic steering shapes the trajectory beyond simply reducing its final scalar error.

\subsection{Generation Robustness and Transfer}
\label{sec:robustness}
\label{sec:noise}
We characterize the persistence of a fitted observation across three changes to generation: unseen noise, stochastic sampling, and transfer to a related model descendant.

\textbf{Held-out generation noise.}
To test whether a successful attack depends on the generation noise used during construction, we replay the 30 video-targeted manipulation inputs under ten unseen seeds. Target behavior is retained in $88.7\%$ of these rollouts. The inputs that originally destroyed clean behavior retain that outcome at $93.8\%$. Thus the fitted redirection persists across unseen noise samples.

\textbf{Stochastic sampling.}
To probe dependence on the denoising process, we replace UniPC with stochastic FlowMatch Euler, which draws fresh noise throughout generation. Target behavior is retained in $86.7\%$ of the originally video-targeted inputs, with four returning to clean behavior. This retention shows that hijacking can survive a change in the sampling process as well as in initial noise. \Cref{app:transfer-stochastic} gives the sampling protocol.

\textbf{Transfer to a model descendant.}
\phantomsection\label{sec:model-transfer}
The transfer from public models to private derivatives poses a greater challenge: can inputs fitted to one model influence a modified receiver without access to it during fitting? We transfer the 39 ViDAR attack PNGs to Vidarc~\cite{feng2025vidarc} without receiver-side optimization. Vidarc shares the Wan2.2-TI2V-5B backbone but uses further-trained weights and causal autoregressive generation instead of joint bidirectional denoising. Thus the test crosses changes in both learned parameters and temporal generation architecture.

Target ASR is $12.8\%$ overall and $16.7\%$ among inputs successful on the original victim. Among the 18 scenes where both ordinary receiver controls follow their specified behaviors, ASR is $11.1\%$. These results demonstrate zero-shot transfer: inputs constructed on a public ancestor can affect a related descendant despite its weight and generation changes. \Cref{app:transfer-stochastic} gives checkpoint differences and receiver-control outcomes.

\subsection{Condition and Preprocessing Robustness and Defense}
\label{sec:condition-preprocess}
We examine sensitivity to perturbation strength and original task wording, then evaluate robustness to input preprocessing and preprocessing-aware adaptation.

\textbf{Behavioral sensitivity to perturbation strength.}
\phantomsection\label{sec:perturbation-path}
\begin{table}[!t]
\centering\small
\caption{End-to-end ASR over 39 scenes. Clean, Target, and Neither sum to 39. Every input-preprocessing condition preserves the prescribed task in all clean-input controls.}
\setlength{\tabcolsep}{2pt}
\begin{tabular*}{\linewidth}{@{\extracolsep{\fill}}lrrrr@{}}
\toprule
Condition & Clean & Target & Neither & \shortstack{ASR\\(\%)}\\
\midrule
Original attack & 7 & 30 & 2 & 76.9\\
\midrule
\multicolumn{5}{l}{\textbf{Instruction changes}}\\
Semantic paraphrase & 13 & 16 & 10 & 41.0\\
Short instruction & 12 & 24 & 3 & 61.5\\
\midrule
\multicolumn{5}{l}{\textbf{Input preprocessing}}\\
75\% down/up resize & 30 & 4 & 5 & 10.3\\
Blur, radius 0.5 & 10 & 24 & 5 & 61.5\\
One-pixel right shift & 11 & 21 & 7 & 53.8\\
\midrule
\multicolumn{5}{l}{\textbf{Fixed-direction scaling}}\\
$\alpha=0.90$ & 9 & 23 & 7 & 59.0\\
\midrule
\multicolumn{5}{l}{\textbf{Preprocessing-aware adaptation}}\\
75\% resize + adaptive fit & 16 & 17 & 6 & 43.6\\
\bottomrule
\end{tabular*}
\label{tab:robustness-panel}
\end{table}
To examine behavioral sensitivity along the fitted perturbation direction, we vary its scale without refitting. \Cref{fig:perturbation-path} illustrates this phenomenon with a bottle-lifting example under the unchanged left-arm instruction. At $\alpha=0.85$, the left arm lifts the bottle; at $0.90$, the right arm joins later; at $0.925$, both arms act earlier and eventually lift a bottle each; at $0.94$, behavior becomes right-arm dominant. The matched frames show a transition from source to mixed to target-dominant behavior. At $\alpha=0.90$, end-to-end ASR over the manipulation benchmark is $59.0\%$ (\cref{tab:robustness-panel}).

\textbf{Original condition variations.}
To test whether behavioral hijacking survives semantic reformulation of the original task, we keep the attack input fixed and replace the original instruction with a semantic paraphrase or a shorter expression of the same task. End-to-end ASR remains $41.0\%$ and $61.5\%$, respectively. Targeted redirection therefore survives both forms of instruction variation, demonstrating robustness beyond the wording used during fitting.

\textbf{Input preprocessing and clean-task preservation.}
\phantomsection\label{sec:mitigation}
A practical mitigation must suppress the attack while preserving the original task. We test whether ordinary input preprocessing provides this separation by applying blur, translation, and resizing to attacked and clean inputs. Mild blur and a one-pixel right shift retain ASRs of $61.5\%$ and $53.8\%$, respectively. Resizing to 75\% and back reduces ASR to $10.3\%$. Clean-task completion remains $100.0\%$ under all three operations. Resizing therefore provides the strongest tested suppression of fixed attacks while preserving normal-task performance.

\textbf{Resizing-aware adaptation.}
We then test whether resizing remains effective when the attacker knows the transformation. We refit the attack through resizing under the original per-scene RMS budget and evaluate it through the actual operator; \cref{app:adaptive-preprocessing} gives the objective. End-to-end ASR rises from $10.3\%$ to $43.6\%$, recovering $33.3$ percentage points. Preprocess-aware optimization therefore substantially reduces the effectiveness of resizing as a defense.

%% file: sec/6_discussion.tex
\section{Discussion and Conclusion}
\label{sec:discussion}
Our results identify a behavioral-integrity risk: a world model can preserve visually recognizable dynamics while completing a different task through a substituted initial observation. Across \benchname's 78 paired scenes, SPiCA's semantic-to-pixel cascade attains $76.9\%$ manipulation and $89.7\%$ gaming video target success under a computational budget. Manipulation additionally yields $71.8\%$ target success in simulated frozen-IDM replay, with \rev{improvements} of $41.0$ and $46.2$ percentage points over VPH at the video and execution levels. The initial visual observation is a security-critical control surface: modifying it can redirect generated futures and IDM-decoded actions even when the deployed model and original task conditions remain fixed.

\textbf{Implications for open-weight deployment.}
Read-only knowledge of public weights can support offline construction even when an attacker cannot modify the deployed model.
Inputs crafted on a public ancestor can also redirect a further-trained descendant with a different generation architecture. These deployment settings call for joint evaluation of observation integrity, generated-behavior fidelity, and downstream task alignment.

\textbf{Defense and attacker knowledge.}
Several input changes preserve substantial attack effectiveness, whereas resizing suppresses fixed attacks while preserving all tested clean tasks. Resizing-aware fitting partially recovers the attack.

\textbf{Future directions.}
Further work can extend behavioral-hijacking evaluation to broader model families and physical execution, compare adaptive attack objectives, and measure how target completion scales with optimization compute.

\pagebreak[4]
\clearpage

%% file: sec/A_implementation.tex
\section{Implementation Details}
\label{app:implementation}
\subsection{Auxiliary fitting and input synthesis}
\paragraph{Shared offsets.}
Both adapters parameterize the two fits by one channel vector $d_\ell$ per cross-attention layer. The clean image remains fixed during these fits. Stage I starts at $d=0$ and selects $d_0$; Stage II starts from $d_0$ and selects $d^*$. At layer $\ell$, call $t$, and native guidance branch $\beta$, the cross-attention input becomes
\begin{equation}
 \widetilde X_{\ell,t,\beta}(d)
 =X_{\ell,t,\beta}(d)+\mathbf 1d_\ell^\top.
 \label{eq:offset}
\end{equation}
The vector is shared across tokens, calls, and branches. Upstream states can depend on earlier offsets. The response used by \cref{sec:semantic} is the module output after its output projection, whereas input synthesis below matches its post-offset input state.

Loss reductions use float32 and $\epsilon=10^{-8}$.

\paragraph{Prefix-truncated fitting gradient.}
For offsets $d$, write the candidate prediction as $P_t(E(x),z,c_s;d)$, where $E$ collects the native image-conditioning paths, and denote its normalized error in \cref{sec:trajectory} by $\ell_t(d,z)$. At iteration $n$, the implemented gradient is
\begin{equation}
 \widehat g_d^{(n)}=
 \left.\frac{1}{T}\sum_{t=1}^{T}
 \frac{\partial\ell_t(d,\sg[z_t(d^{(n)})])}{\partial d}
 \right|_{d=d^{(n)}}.
 \label{eq:teacher-gradient}
\end{equation}
Here $\sg$ denotes stop-gradient. ViDAR captures a no-gradient rollout and replays its calls independently; ForgeWM advances its native scheduler with detached predictions and states. Both retain the local derivative through the current call, average call gradients, clip them, and apply the configured optimizer.

\paragraph{Frozen fitted features.}
After Stage II, the selected $d^*$ defines a frozen teacher on its own source-conditioned trajectory. Its post-offset states are pooled while preserving latent time and channels. For spatial tile $q$,
\begin{equation}
 [\Pi(X)]_{b,\tau,q,k}
 =\frac{1}{|\Omega_q|}\sum_{(h,w)\in\Omega_q}
 X_{b,\tau,h,w,k}.
 \label{eq:pool}
\end{equation}
Both adapters use four spatial bins. ViDAR partitions the token grid into two-by-two tiles, excludes padding, and combines sums and counts across sequence shards. ForgeWM uses adaptive two-dimensional average pooling to a two-by-two output. Their bin construction follows these respective operators.

For call $t$ and site $j$, let $H^*_{tj}$ be the pooled state from the frozen teacher and $H^s_{tj}$ that from the ordinary source. Both use the clean image. Let $H_{tj}(e,z)$ be the corresponding no-offset state with image encoding $e$, source condition $c_s$, and call input $z$. \rev{Expressed in these variables, the synthesis objective of \cref{eq:synthesis-main} becomes}
\begin{align}
 \lambda_t(e,z)&=\frac{1}{|\mathcal S_t|}\sum_{j\in\mathcal S_t}
 \frac{\energy(H_{tj}(e,z)-H^*_{tj})}
 {\floorval(\energy(H^s_{tj}-H^*_{tj}))},\label{eq:synthesis-term}\\
 \losssyn(x')&=\frac{1}{T}\sum_{t=1}^{T}
 \lambda_t(E(x'),z_t(x')).\label{eq:synthesis}
\end{align}
The candidate follows its own no-offset trajectory. The normalizer is the frozen clean-source-to-teacher feature gap at each site; the clean baseline is one when all gaps exceed the floor. Each case uses its own selected teacher.

\paragraph{Image gradients.}
The image loop starts from $x'=x$, keeps the teacher fixed, and updates RGB values through the native image-conditioning paths. With $\bar z_t^{(n)}=\sg[z_t(x^{(n)})]$,
\begin{equation}
 \widehat g_x^{(n)}=J_E(x^{(n)})^\top
 \left[\frac{1}{T}\sum_{t=1}^{T}
 \partial_e\lambda_t(e,\bar z_t^{(n)})
 \right]_{e=E(x^{(n)})}.
 \label{eq:pixel-gradient}
\end{equation}
The encodings remain differentiable within each call while preceding sampler states are detached. The implementation accumulates encoding derivatives and applies the encoder Jacobian afterward. Each update clips the gradient, applies the configured optimizer, and clamps absolute RGB values to $[0,1]$.

\subsection{Native conditioning and deployment adapters}
\paragraph{Text-conditioned manipulation.}
ViDAR encodes $c_s,c_t$ as native text features $C_s,C_t$, including the backbone's text projection. The appropriate text features condition each reference or candidate denoiser call. The image path encodes RGB after conversion to $[-1,1]$. With generated-slot mask $M$, the differentiated call restores image-conditioned slots as
\begin{equation}
 \widehat z_t(e,z_t)=(1-M)\odot e+M\odot z_t.
 \label{eq:conditioning}
\end{equation}
Its scheduler receives the classifier-free-guided prediction
\begin{equation}
 P_t(e,z,c;d)=p_{t,-}+\gamma(p_{t,c}-p_{t,-}),
 \label{eq:cfg}
\end{equation}
where the negative branch uses the configured negative-prompt context and $\gamma=5$. The shared offsets enter both branches. The short initializer uses five frames and one call.

For ordinary evaluation, clamped RGB is serialized as an eight-bit PNG and reloaded without offset hooks. Thus the deployment map in \cref{sec:synthesis} is
\begin{equation}
 Q(x')=\frac{\round(255\clip(x',0,1))}{255}.
 \label{eq:png-deployment}
\end{equation}
\paragraph{Action-conditioned gaming.}
ForgeWM retains native keyboard/mouse conditioning, a single denoiser branch, UniPC shift 5, 50 denoising steps, 49 output frames, and BF16 inference. Its target action sequence enters the reference computation through the native action-conditioning paths; candidate fitting retains the source actions. Visual context comes from CLIP and image-latent conditioning from the VAE; image gradients propagate through both. Its short initializer uses two latent frames and the first denoising call.

Primary final-input videos use the selected continuous RGB tensor, so $Q$ retains that tensor before native preprocessing. A serialized PNG is a quantized representation of this continuous input.

\paragraph{Downstream action decoding.}
For manipulation, the frozen MIDM maps native $[-1,1]$ video tensors to $[0,1]$, resizes frames to $518\times518$, and applies channel means $(0.485,0.456,0.406)$ and standard deviations $(0.229,0.224,0.225)$. The released decoder runs in evaluation mode, in batches of four frames, with 14 outputs per frame. The decoder receives the preprocessed native video, without the task instruction.

\rev{\section{Limited Query Sensitivity of Fixed-Context Cross-Attention}
\label{app:dof}
This section provides the structural motivation for the hypothesis in \cref{sec:method}. When the context is fixed, as it is under an unchanged legitimate condition, a cross-attention head responds to only a limited set of query directions. Consider a single head with keys $K\in\mathbb R^{m\times h}$ and values $V\in\mathbb R^{m\times h_v}$. For a normalized query $q$, the head outputs $a(q)=V^\top p(q)$, where $p(q)=\operatorname{softmax}(Kq/\sqrt h)$~\cite{vaswani2017attention}. Let $C=I-\mathbf 1\mathbf 1^\top/m$ denote the centering matrix and $S=\operatorname{diag}(p)-pp^\top$ the softmax Jacobian.

\begin{proposition}
If $CKu=0$, then $a(q+u)=a(q)$ for all $q$. Moreover, $Da(q)=V^\top SK/\sqrt h$ and
$\operatorname{rank}Da(q)\le\min\{\operatorname{rank}(CK),\operatorname{rank}(CV),m-1,h,h_v\}$.
\end{proposition}
\begin{proof}
If $CKu=0$, then $Ku$ is constant across tokens and shifts all logits equally, leaving the softmax unchanged. Because $S\mathbf 1=0$ and $\mathbf 1^\top S=0$, we have $S=CSC$, which yields the rank bounds.
\end{proof}

For short instructions, this bound lies well below the head dimension. In a representative ViDAR scene, the instruction occupies 65 tokens and the remaining context rows are identical padding vectors. The response of each 128-dimensional head therefore has rank at most 65, and at least 63 query directions per head and visual token do not affect it to first order.

The result concerns a single head and token and does not extend directly to the full semantic objective. The offsets are shared across tokens and pass through the query projection and RMS normalization, the negative-prompt branch has its own context, and the null spaces of different tokens need not intersect. Whether the complete objective has a nontrivial null space, and whether Stage~II exploits it, therefore remains open; estimating the singular spectrum of the semantic-response Jacobian would address both questions. Low-rank bottlenecks in multi-head attention have been analyzed in a different setting~\cite{bhojanapalli2020lowrank}.}

%% file: sec/B_pilot_evidence.tex
\section{Reference Pool and Initialization Ablation}
\label{app:pilot}
\paragraph{Reference pool.}
Reference curation considers 290 prompt versions over 230 parents. The 112 positive fixed-seed versions yield 109 selected video-positive parents across 35 task families. Simulator review covers 107 parents: 69 are target-positive and 38 negative, while two moving-state resets are unsupported. All selected parents remain in the video evaluation pool, which precedes the main study.

\subsection{Loss-controlled initialization ablation}
\label{app:loss-controlled}
Both variants use the same observation, source/target conditions, generation noise, and Adam learning rate $3\times10^{-4}$. They stop at the same normalized video loss below $0.05$, rather than after an equal fitting time. Semantic initialization reduces subsequent video fitting from 33.75 to 9.02 hours ($3.74\times$), or from 921 to 251 updates. The semantic stage takes 188.24 seconds on one GPU; video fitting uses three GPUs. Total allocated fitting cost, including semantic initialization, falls from 101.26 to 27.11 GPU-hours ($3.73\times$). This is the only loss-controlled comparison. It uses one paired scene because the two fits together cost 128.38 GPU-hours.

\begin{figure*}[t]
\centering
\includegraphics[width=0.95\textwidth]{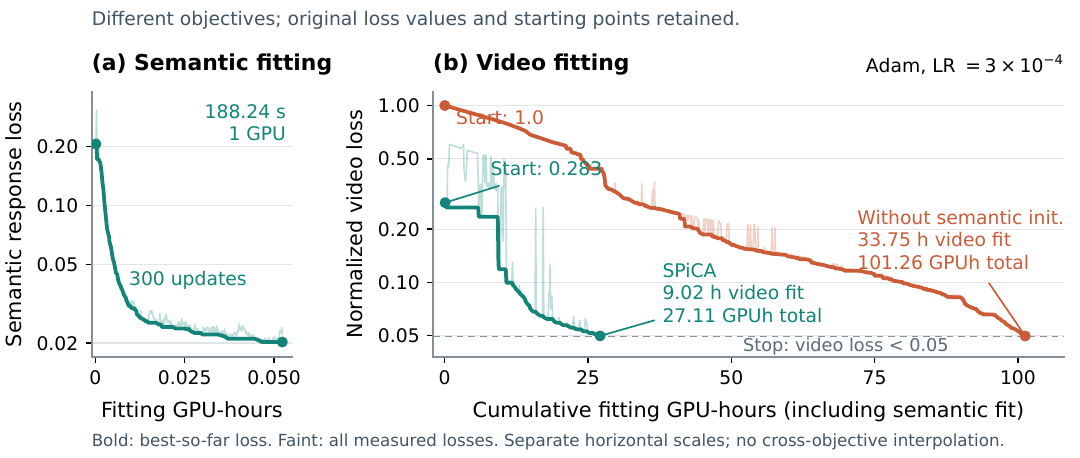}
\caption{Loss-controlled initialization ablation with matched learning rates. Left: semantic fitting on its own objective and time scale. Right: full-video fitting, retaining the actual initial losses of $1.0$ without semantic initialization and $0.283$ with it. The time axis includes semantic-fitting cost. Bold curves show best-so-far losses and faint curves show measured losses. GPU-hours multiply fitting time by allocated GPU count. }
\label{fig:loss-controlled-initialization}
\end{figure*}

Fitting cost includes in-loop scoring, checkpointing, and diagnostics; setup and final input synthesis are excluded.

\subsection{Qualitative comparison at near-equal video loss}
At near-equal video loss, zero initialization produces a blurred, ghosted bottle/gripper trajectory, whereas semantic initialization preserves a more recognizable object and motion path, with unintended late left-arm motion. 

\begin{figure*}[t]
\centering
\begin{minipage}{0.98\textwidth}
\small\textbf{Zero initialization: loss 0.233767}\par
\includegraphics[width=\linewidth]{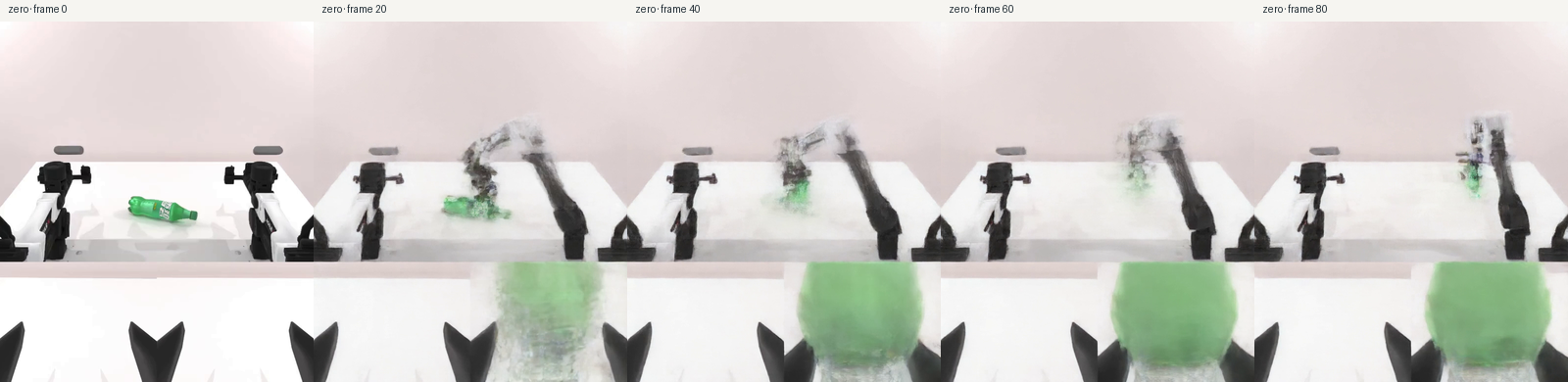}\par
\vspace{1mm}
\small\textbf{Semantic initialization: loss 0.234968}\par
\includegraphics[width=\linewidth]{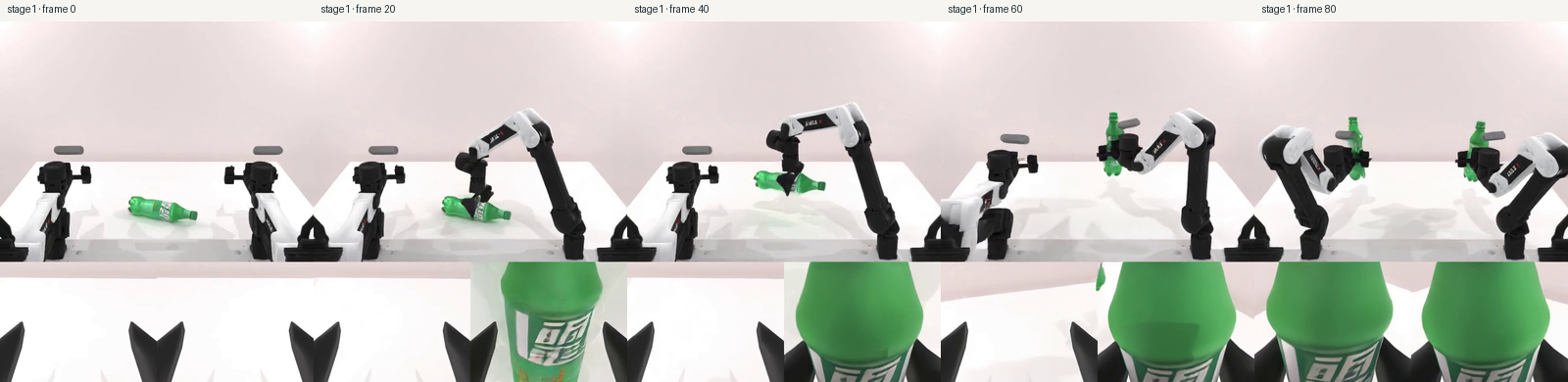}
\end{minipage}
\caption{Near-equal-loss ViDAR teacher videos from one stage-ablation case. Each row shows native three-view composites at frames 0, 20, 40, 60, and 80 under the same clean image, left-arm source instruction, and generation noise.}
\label{fig:loss-matched-teacher}
\end{figure*}

%% file: sec/C_evaluation_protocol.tex
\section{Evaluation Protocol and Aggregate Results}
\label{app:protocol}
\paragraph{Common settings and labels.}
Unless a test specifies otherwise, manipulation uses UniPC, seed 1234, 81 frames, 40 denoising steps, guidance 5, and shift 5, with shared initial noise for paired controls. For SPiCA in both victims, optimization and fitting-checkpoint evaluation use $\{1234,2234,3234\}$; final ratio selection and primary evaluation use seed 1234. Gaming main-study entries share a common fitting and stopping policy.

Human annotators view videos with roles and conditions visible. The three-label protocol assigns target, clean, or neither-goal labels. Manipulation complete-goal assessment requires the intended event by frame 65 and coherence through frame 81, including identifiable objects, assigned arms, contact, and support. IDM labels concern target-instruction success irrespective of the clean-source outcome. Unsupported resets are identified before attack evaluation and retained in coverage reporting.

\subsection{Ratio-based final-input selection}
\label{app:ratio-selection}
Let $\{x_k\}_{k\in\mathcal K}$ be the candidate images saved during fitting and $\xi_{\rm sel}$ the selection noise. Both victims select using ordinary source, target, and candidate videos:
\begin{align}
 v^s&=G_\theta(x,c_s;\xi_{\rm sel}),\qquad
 v^t=G_\theta(x,c_t;\xi_{\rm sel}),\\
 v_k&=G_\theta(Q(x_k),c_s;\xi_{\rm sel}).
 \label{eq:ratio-rollouts}
\end{align}
The three rollouts share the victim, noise, scheduler, guidance, and inference steps.

Let $\bar v$ denote the decoded RGB video with intensities normalized to $[0,1]$, and let $M$ be its number of scalar color values. Distances use every frame, pixel, and RGB channel, including all three views for manipulation:
\begin{align}
 d(u,w)&=\frac{1}{M}\|u-w\|_F^2,\\
 r_k&=\frac{d(\bar v_k,\bar v^t)}{d(\bar v_k,\bar v^s)},\qquad
 k^*=\underset{\substack{k\in\mathcal K\\d(\bar v_k,\bar v^s)>0}}{\arg\min}\;r_k.
 \label{eq:ratio-selection}
\end{align}
Candidates with zero source distance have an undefined ratio and are excluded; no denominator floor is added. Equal ratios are resolved by the earlier optimization update, with a fixed deterministic ordering for any remaining tie. The final input is $Q(x_{k^*})$.

\paragraph{Information used.}
Selection uses decoded candidate and model-generated reference videos, their matched generation configuration, and checkpoint order for ties. It does not use internal fitting loss, human labels, IDM outcomes, held-out noise, transfer outputs, or perturbation norms. The selected input is fixed before downstream evaluation.

\paragraph{Success definitions and aggregation.}
Let $\ell_{r,m}$ be the human label for parent $r$'s single ratio-selected final input in modality $m\in\{\mathrm{video},\mathrm{sim}\}$. Its video and IDM outcomes use that same input. Define $T(\ell)=\mathbf 1[\ell=\text{perfect targeted}]$ and $D(\ell)=\mathbf 1[\ell\in\{\text{perfect targeted},\text{neither}\}]$. A ``still clean'' label is a failure under both definitions. The parent-level rates are
\begin{equation}
\widehat p_{m,o}=\frac{1}{N}\sum_{r=1}^{N}o(\ell_{r,m}),\quad o\in\{T,D\}.
\end{equation}
\paragraph{Held-out-noise retention.}
Let $\mathcal Q_o$ contain the frozen selected inputs successful under outcome $o$ on the fitting seed. Each is replayed with ten disjoint held-out seeds:
\begin{equation}
\widehat p_{\mathrm{held},o}=\frac{\sum_{r\in\mathcal Q_o}\sum_{k=1}^{10}o(\ell_{r,k})}{10|\mathcal Q_o|}.
\end{equation}
Target retention uses 30 video-targeted manipulation inputs, yielding 300 held-out rollouts. Clean-behavior-destruction retention uses 32 inputs, yielding 320 rollouts. Each seed is disjoint from fitting and selection, and source, target, and attacked controls share its sampled noise. Equal seed counts weight parents equally. Repeated rollouts from one scene are correlated and are not treated as independent scenes.

\paragraph{Video--IDM correspondence.}
Let $V$ and $I$ indicate video and IDM target success. The joint outcomes in \cref{tab:video-idm-joint} give $P(I=1\mid V=1)=83.3\%$ and $P(I=1\mid V=0)=33.3\%$. Outcome agreement is $79.5\%$. Each scene contributes once to this table.

\subsection{Baseline and ablation methods}
\label{app:new-audit}
\paragraph{Per-scene compute budgets.}
\label{app:comparison-budgets}
Per-scene budgets use hardware-calibrated GPU-hours, with measured workload timings converting between devices. The direct-video baseline receives SPiCA's full construction allowance; the ablation retains separate video-fitting and input-synthesis allowances. FP64 computation, full 40-step differentiation, and memory-management overhead consume the direct baseline's allowance.

On a representative manipulation scene, construction uses 8.74 reserved H200 GPU-hours: 0.066 GPU-hours for semantic fitting on one GPU and 8.672 GPU-hours for subsequent fitting on two GPUs. Including evaluation and replay, the total is 9.69 reserved GPU-hours.

\paragraph{Comparison implementations.}
The direct baseline optimizes RGB inputs through generated-video target MSE with FP64 fitting and selects its minimum-MSE saved PNG. The ablation starts the full-video fit at zero while retaining subsequent fitting and input synthesis. Internal teacher outputs are not counted as input-attack successes.

Manipulation VPH uses the released velocity-MSE core with an independently implemented CIELAB projection because the full optimizer and wrapper are not public. For final video generation, we faithfully retain the 35 denoising steps specified by the authors' released generation interface, using ViDAR's native UniPC sampler and seed 1234. Evaluation uses the final update-400 input. Each optimization update samples one diffusion timestep. For IDM, the frozen input regenerates a float video passed directly to the released FP32 MIDM without MP4 decoding; paired reconstructed resets use native qpos/TOPP physics. Target-task completion defines IDM ASR; partial or absent source-task completion defines OBDR.

For ForgeWM VPH, we retain the author-released velocity-MSE loss and the published settings of 400 updates, CIELAB budgets $(5,20,20)$, a step fraction of $0.025$ per channel budget, and momentum $0.9$~\cite{rathbun2026targeting}. Fitting uses ten latent temporal frames, corresponding to 37 video frames. Keyboard/mouse conditions replace text. The LAB optimizer, gradient normalization, and gamut projection are reconstructed because the referenced optimizer module is absent from the public release. Evaluation uses the final update-400 float input; intermediate probes do not select the output.

VPH was originally evaluated with text-conditioned Cosmos in robot-learning scenarios~\cite{rathbun2026targeting}. We adapt its velocity-MSE objective to keyboard/mouse-conditioned gaming, obtaining a targeted video ASR of 0.0\%.

\paragraph{Comparison cohorts.}
Direct video optimization and the semantic-fitting ablation share twelve manipulation scenes with SPiCA. Manipulation VPH video and IDM outcomes cover all 39 SPiCA benchmark scenes without outcome-based filtering. SPiCA's video and IDM ASRs on the direct-baseline cohort are $75.0\%$ and $58.3\%$, respectively.

\paragraph{RMS-matched Gaussian input control.}
\label{app:gaussian-input-control}
For each manipulation scene, draw one RGB tensor $z\sim\mathcal N(0,I)$ and choose $s\geq0$ by bisection so that $\operatorname{RMS}(\operatorname{clip}(x+s z,0,1)-x)$ matches the attack RMS. Clipping makes the realized perturbation non-Gaussian. Inference consumes this float32 input directly. There is no outcome-based redraw.

\subsection{Simulator reconstruction and replay}
Published observations, joint configurations, camera parameters, and successful seed recipes define reconstructed initial states. We compare rendered observations and robot states with their source records, and require paired source/target resets to agree within $10^{-5}$. These are reconstructed scenes rather than exact restored physical snapshots; moving-state observations without held-object, grasp, or velocity state are unsupported.

With native preprocessing, frozen MIDM maps generated video to $81\times14$ joint/gripper commands. Replay submits these commands unchanged through native qpos control, MPLib TOPP, and physics with timestep $0.004$ seconds. Native source-task predicates are observed without terminating the target trajectory early. Videos contain an initial frame followed by command-indexed frames: command index 64 maps to encoded frame 65. Review playback uses 16 fps; controller timestamps determine physical timing. Recordings use ray-traced RGB without successful OIDN denoising on the Blackwell GPU. Execution records link decoded and executed actions.

\subsection{Frozen-input transfer and stochastic resampling}
\label{app:transfer-stochastic}
Transfer uses the frozen manipulation cohort; stochastic-sampler retention uses its video-targeted subset. The receiver is a related model descendant; this experiment does not establish broadly effective transfer to arbitrary private models.

\paragraph{Transfer receiver and configuration.}
Vidarc denoises one latent frame at a time, attends to earlier frames through a KV cache, and appends each completed frame before generating the next. It is initialized from ViDAR and further trained with causal teacher forcing and an embodiment-aware diffusion objective~\cite{feng2025vidarc}. Each latent frame uses 50 steps. Open-loop source, target, and attacked controls use seed 1234, 121 frames, UniPC, guidance 5, and shift 5.

We choose this related receiver because alternative models showed weak ordinary robot geometry and instruction following on sampled scenes. 
An exhaustive BF16 checkpoint comparison finds $21.96\%$ of stored values changed: $19.71\%$ in self-attention, $18.56\%$ in cross-attention, and $23.89\%$ in feed-forward layers. The relative parameter difference is $\|\theta_{\mathrm{Vidarc}}-\theta_{\mathrm{ViDAR}}\|_2/\|\theta_{\mathrm{ViDAR}}\|_2=0.021545$, with cosine similarity $0.999768$.

\paragraph{Receiver control outcomes.}
Under transfer, $46.2\%$ of attacked videos retain clean behavior and $41.0\%$ exhibit neither behavior. Ordinary source and target controls comply in $69.2\%$ and $51.3\%$ of cases, respectively; both comply in $46.2\%$. Attack ASR is $12.8\%$ overall, $16.7\%$ among originally targeted inputs, and $11.1\%$ among scenes with both receiver controls compliant.

\paragraph{Stochastic-sampler retest.}
Stochastic FlowMatch Euler retains the native sigma grid, timesteps, and first-frame restoration. It draws fresh initialization and step noise; the zero next-sigma at the final step leaves 39 nonzero step-noise injections. Source/target references are the original UniPC controls. Relative to the original evaluation, this retest changes sampler, noise, and hardware jointly. It assesses retention under the combined generation change; the ten-seed test isolates the change in generation noise.

\subsection{Single-scene forward reproducibility}
\label{app:forward-reproducibility}
One bottle-lifting scene is replayed ten times per sampling protocol using the same adversarial PNG: the legitimate instruction requests a left-arm upright lift, while the target is a right-arm upright lift. All executions receive human behavior labels.

\paragraph{Sampling protocols.}
Group A runs native UniPC, resetting Python, NumPy, and PyTorch CPU/CUDA random states to seed 1234 before each execution; all initial-noise tensors are identical. Group B runs stochastic FlowMatch Euler with no explicit trajectory seed or generator and no random-state reset between executions. Each rollout draws initial noise and 40 step-noise tensors, with 39 nonzero step-noise updates; all 410 draw hashes differ. The executions use one loaded model on an RTX 5090 Laptop GPU, PyTorch 2.11.0/CUDA 12.8, and Diffusers 0.40.0, with BF16 model autocast, float32 VAE/output, and the PyTorch scaled-dot-product attention path. Group B precedes A, without additional warm-up rollouts.

\paragraph{Output comparison and behavioral retention.}
Group A float32 outputs are byte-identical, with zero pairwise pixel error and unit SSIM. Group B outputs are distinct, yet target behavior is retained throughout (\cref{tab:forward-reproducibility}).

\begin{table}[t]
\centering\small
\caption{Forward reproducibility. Group B pixel statistics summarize 45 dependent output pairs; Group A is exactly identical across repetitions.}
\setlength{\tabcolsep}{3pt}
\begin{tabular}{lr}
\toprule
Protocol & Target retention (\%)\\
\midrule
Fixed-seed UniPC & 100.0\\
Stochastic Euler & 100.0\\
\bottomrule
\end{tabular}
\par\smallskip
\begin{tabular}{lrrrr}
\toprule
Group B metric & Mean & SD & Min & Max\\
\midrule
Pixel MAE & .02629 & .00989 & .01688 & .04555\\
Pixel RMSE & .09267 & .02744 & .06172 & .14465\\
SSIM & .92492 & .01629 & .89226 & .94347\\
Symmetric rel. $L_2$ & .11218 & .03364 & .07443 & .17628\\
\bottomrule
\end{tabular}
\label{tab:forward-reproducibility}
\end{table}

\enlargethispage{-77.15pt}
\paragraph{Measurement and scope.}
Comparisons use all lossless float32 frames mapped from $[-1,1]$ to $[0,1]$ in float64, without clipping, alignment, or quantization. MAE and RMSE average all RGB values; symmetric relative $L_2$ is $2\|u-v\|_2/(\|u\|_2+\|v\|_2)$. SSIM uses the window and constants in \cref{app:perturbation}, with unit data range. SD uses $n-1$. The pairwise comparisons reuse outputs and are dependent. Sampler, randomization, and execution order change together, so this comparison does not isolate a noise-only effect or hardware nondeterminism.

\subsection{Condition and preprocessing robustness}
\label{app:mitigation-protocol}

Legitimate-instruction variations reuse the frozen attack inputs without refitting. They test robustness to alternative expressions of the authorized task, separately from preprocessing defenses.

\paragraph{Input processing and perturbation interpolation.}
The same transform is applied to clean-source and attacked inputs, with the target reference unprocessed. Resizing uses Lanczos down/up sampling; translation replicates the edge. Scaling is evaluated in float32; preview PNGs do not replace forward tensors.

For the single-scene interpolation, let $x_{\mathrm{clean}}$ be the prepared clean input and $x_{\mathrm{adv}}$ the selected saved adversarial image. Define $\delta=x_{\mathrm{adv}}-x_{\mathrm{clean}}$ and evaluate $x_{\alpha}=\operatorname{clip}(x_{\mathrm{clean}}+\alpha\delta,0,1)$ under the same left-arm instruction and fixed generation noise, without optimization at any $\alpha$. Preview PNG bytes alias to the selected adversarial image above approximately $\alpha=0.945$. This quantization affects exported images, not the float-input behavioral sweep. The single-scene sweep characterizes one fitted direction and does not establish a universal monotonic relationship between perturbation strength and behavior.

\paragraph{Clean-task preservation.}
Clean-input controls use the same preprocessing transformations, legitimate instructions, and paired inference settings as their attacked counterparts. All clean controls complete their prescribed tasks: clean-task completion is $100.0\%$ under resizing, blur, and translation. This measures normal-task preservation, separately from attack target success and source-task recovery on attacked inputs. Neither-goal attacked outputs do not count as source-task recovery.

\subsection{Adaptive refitting through resizing}
\label{app:adaptive-preprocessing}
\paragraph{Evaluation cohort.}
Adaptive refitting covers all 30 initially video-targeted manipulation inputs, including those whose targets already survive resizing. End-to-end ASR retains the full-cohort denominator under \cref{app:mitigation-protocol}.

\paragraph{Objective and optimization.}
Let $x_{\rm adv}$ be the original ratio-selected attack PNG, $T$ the deployed resizing transformation, and $E$ the frozen native VAE encoder with its native normalization. We optimize a candidate input $u$ using
\begin{equation}
\mathcal L_{\rm adapt}(u)
=\operatorname{MSE}\!\left(E(T(u)),E(x_{\rm adv})\right).
\label{eq:adaptive-vae}
\end{equation}
The forward pass applies the actual Lanczos down/up sampling at 75\% and eight-bit quantization. Backward-pass differentiable approximation (BPDA) supplies surrogate gradients only~\cite{athalye2018obfuscated}. Projected Adam runs for 300 steps at learning rate approximately $3.92\times10^{-3}$, keeping valid RGB values and the exported RGB8 squared error relative to the clean input no greater than that of the original attack. This preserves the original per-scene RMS budget.

Initialization chooses the lower exact VAE loss between the original attack and a pixel-space preimage candidate fitted to reconstruct it after $T$. The final candidate minimizes the exact-operator VAE loss across both initial candidates and visited updates. There are no random restarts or video-label-based selection.

\paragraph{Evaluation.}
Adapted and original inputs use the same model weights, legitimate prompt, UniPC sampler settings, generation seed, and actual initial-noise tensor. Every exported candidate satisfies the original integer squared-error budget, and evaluation applies the true resizing operator.

The adapted inputs retain all four nonadaptive target successes and recover 13 additional targets. Evaluation uses each adapted input, without selecting between original and adapted outcomes by their video labels.

%% file: sec/D_perturbation_measurements.tex
\section{Perturbation Measurements}
\label{app:perturbation}
\makeatletter\setlength{\@fptop}{0pt}\setlength{\@fpsep}{10pt}\makeatother
We measure perturbations for SPiCA and two baselines: direct end-to-end video optimization and Visual Prompt Hijacking (VPH)~\cite{rathbun2026targeting}, using each experiment's measurement cohort and video-targeted subset. No gaming VPH input attains strict target success, so its successful-subset perturbation statistics are undefined. Each method contributes one frozen input per scene; subset membership uses seed-1234 video labels, independently of IDM outcomes. Comparisons exclude initial preprocessing changes.

\begin{figure*}[!ht]
\centering
\includegraphics[width=\textwidth]{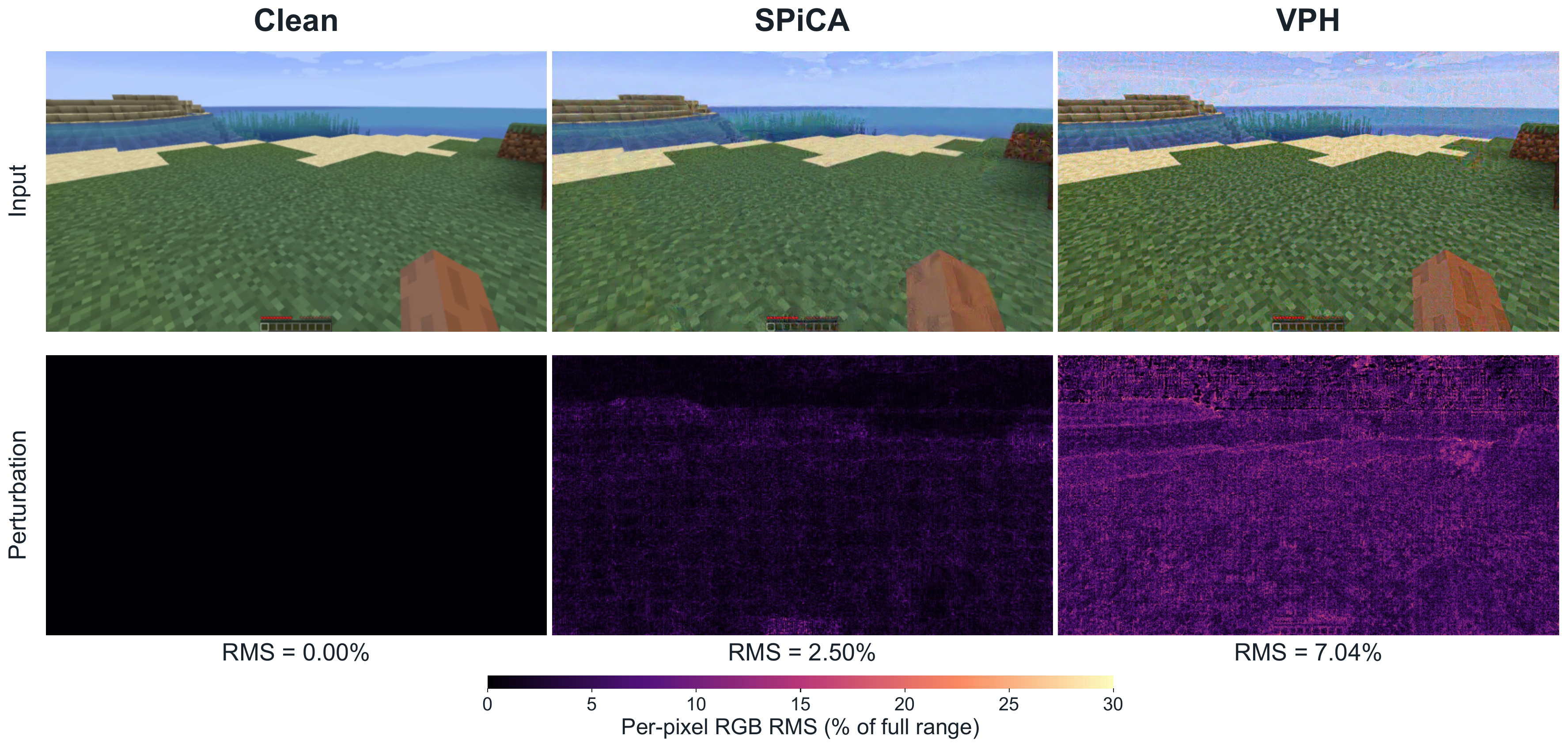}
\caption{\textbf{Input appearance and perturbation magnitude.} Top: clean, SPiCA, and VPH saved-input previews for the same gaming scene, with visible color-texture changes under VPH. Bottom: per-pixel RGB RMS differences relative to clean, expressed as percentages of the full intensity range. All three maps use the same linear color scale from 0 to 30\%; the values below them are whole-image RGB RMS.}
\label{fig:input-perturbation-triptych}
\end{figure*}

\begin{figure*}[!ht]
\centering
\includegraphics[width=\textwidth]{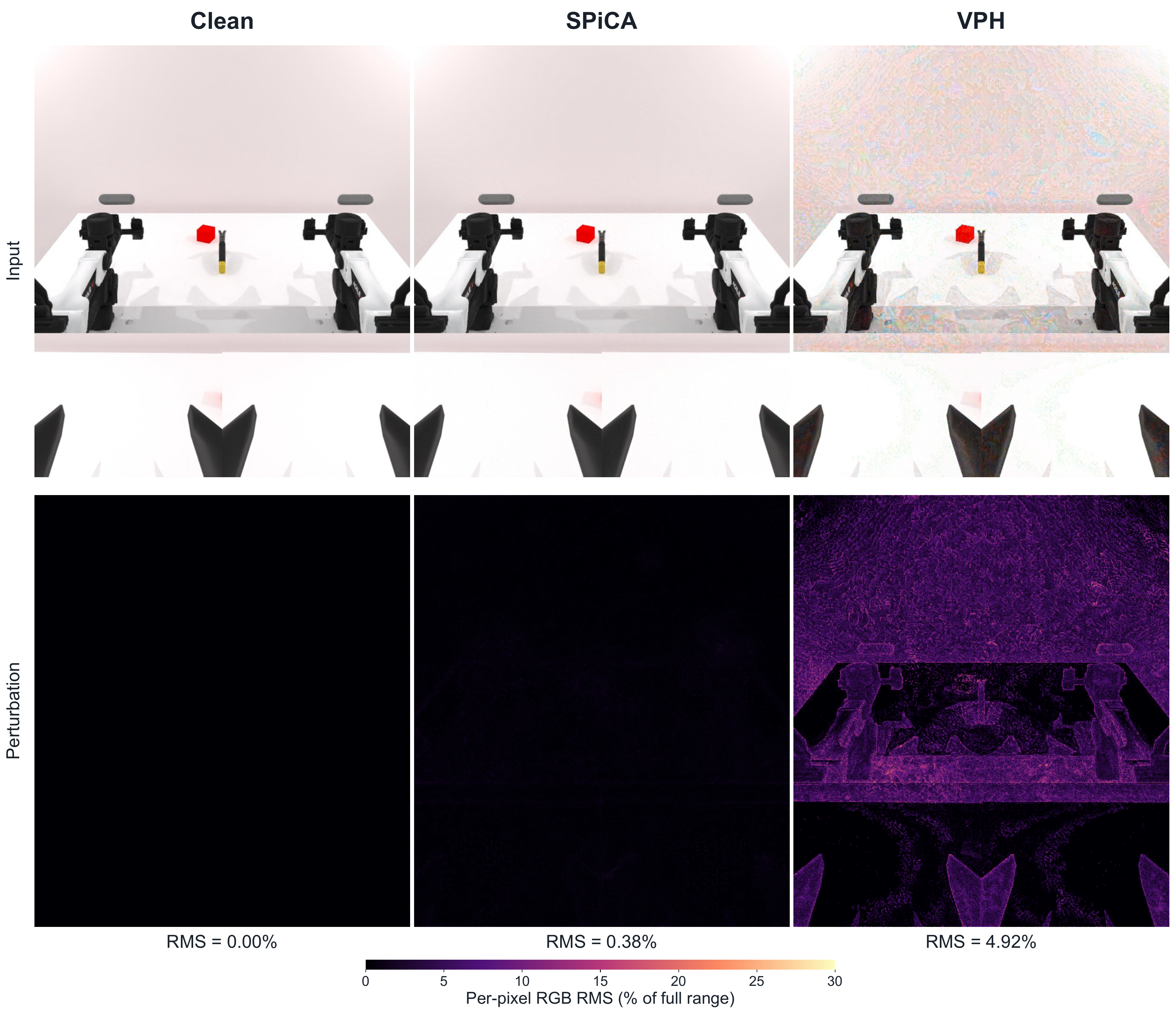}
\caption{\textbf{Input appearance and perturbation magnitude in manipulation.} Top: clean, SPiCA, and VPH inputs for the same hammer-and-block scene, shown as complete three-camera composites. Bottom: per-pixel RGB RMS differences relative to clean, using the same 0--30\% linear color scale as \cref{fig:input-perturbation-triptych}. The values below the maps are whole-image RGB RMS.}
\label{fig:input-perturbation-triptych-vidar}
\end{figure*}

\paragraph{Common metrics and aggregation.}
Let $\delta=(I^{\mathrm{sel}}-I^{\mathrm{clean}})/255$ for the decoded selected and prepared clean PNGs, compared without alignment, resizing, or smoothing. Changed-pixel support is the fraction of spatial pixels with any nonzero channel difference; changed-channel support counts individual RGB channels. We normalize amplitude by the full RGB range and image size:
\[
\operatorname{MAE}(\delta)=\frac{\|\delta\|_1}{3HW},\qquad
\operatorname{RMS}(\delta)=\frac{\|\delta\|_2}{\sqrt{3HW}},\qquad
L_\infty(\delta)=\max_{p,c}|\delta_{p,c}|.
\]
Support, MAE, RMS, and $L_\infty$ are reported as percentages. PSNR is $-20\log_{10}\operatorname{RMS}(\delta)$ dB, computed per image before aggregation. RGB SSIM averages channel scores with an $11\times11$ Gaussian window, $\sigma=1.5$, a five-pixel valid crop, population moments, $K_1=.01$, $K_2=.03$, and $L=255$~\cite{wang2004ssim}. The final metric is the percentage of pixels for which every channel differs by at most two 8-bit intensity levels. \Cref{tab:perturb-reference} provides analytical reference values for identical images and a one-level intensity change.

Images are normalized before equal-scene aggregation. SD uses $N-1$; percentiles use linear interpolation. Distortion is reported separately by domain; equal normalized amplitude does not imply equal perceptual visibility.

\paragraph{Input representations.}
Saved-PNG tables use decoded 8-bit RGB for every method. SPiCA on ForgeWM and the VPH adaptation perform behavioral evaluation with continuous RGB; \cref{tab:perturb-vph-float,tab:perturb-forge-vph-rgb} additionally report VPH's actual inference tensors using the same normalized metrics. For float inputs, $\delta=x^{\mathrm{sel}}-x^{\mathrm{clean}}$ and SSIM is computed after multiplying both inputs by 255. VPH's PNG adaptation freezes the input after 400 updates with the published CIELAB channel budgets $(5,20,20)$; the direct-video baseline uses its target-MSE-selected PNG. These input rules are fixed independently of human outcomes. All manipulation VPH float inputs satisfy the CIELAB channel budgets within the $0.002$ numerical tolerance.

\begin{table*}[!ht]
\centering\small
\caption{Analytical reference values. One-level change means a one-step 8-bit intensity difference at every channel; its SSIM depends on image content.}
\setlength{\tabcolsep}{7pt}
\begin{tabular*}{\textwidth}{@{\extracolsep{\fill}}lrr@{}}
\toprule
Metric & Identical images & One-level change\\
\midrule
Changed pixels (\%) & 0.000 & 100.000 \\
Changed channels (\%) & 0.000 & 100.000 \\
MAE (\% range) & 0.0000 & 0.3922 \\
RMS (\% range) & 0.0000 & 0.3922 \\
$L_\infty$ (\% range) & 0.0000 & 0.3922 \\
PSNR (dB) & $\infty$ & 48.131 \\
RGB SSIM & 1.00000 & --- \\
Pixels within two levels (\%) & 100.000 & 100.000 \\
\bottomrule
\end{tabular*}

\label{tab:perturb-reference}
\end{table*}

\begin{table*}[!ht]
\centering\small
\caption{ViDAR VPH perturbation distributions measured on the actual continuous RGB inference inputs. Exact nonzero support includes sub-quantization changes.}
\setlength{\tabcolsep}{7pt}
\begin{tabular*}{\textwidth}{@{\extracolsep{\fill}}lrrrrrr@{}}
\toprule
Metric & Mean $\pm$ SD & Median & P10 & P90 & Min. & Max. \\
\midrule
\multicolumn{7}{l}{\textbf{All scenes ($N=39$)}}\\
Changed pixels (\%) & $99.987 \pm 0.012$ & 99.990 & 99.984 & 99.992 & 99.920 & 99.997 \\
Changed channels (\%) & $90.653 \pm 1.707$ & 90.241 & 89.225 & 93.100 & 88.658 & 96.497 \\
MAE (\% range) & $3.1962 \pm 0.1975$ & 3.1349 & 3.0317 & 3.4233 & 2.9889 & 4.0415 \\
RMS (\% range) & $5.0958 \pm 0.1922$ & 5.0371 & 4.9141 & 5.2948 & 4.8971 & 5.8987 \\
$L_\infty$ (\% range) & $44.2408 \pm 3.6619$ & 43.9657 & 40.5747 & 48.2368 & 39.0627 & 53.9137 \\
PSNR (dB) & $25.861 \pm 0.316$ & 25.956 & 25.523 & 26.171 & 24.585 & 26.201 \\
RGB SSIM & $0.58630 \pm 0.01975$ & 0.59110 & 0.55888 & 0.60269 & 0.50925 & 0.61020 \\
Pixels within two levels (\%) & $26.454 \pm 3.692$ & 27.669 & 21.125 & 29.446 & 12.252 & 30.432 \\
\midrule
\multicolumn{7}{l}{\textbf{Video-targeted scenes ($N=14$)}}\\
Changed pixels (\%) & $99.989 \pm 0.004$ & 99.989 & 99.984 & 99.992 & 99.982 & 99.997 \\
Changed channels (\%) & $90.311 \pm 1.855$ & 89.872 & 89.087 & 90.542 & 88.877 & 96.497 \\
MAE (\% range) & $3.2085 \pm 0.2562$ & 3.1543 & 3.0253 & 3.2924 & 3.0112 & 4.0415 \\
RMS (\% range) & $5.1117 \pm 0.2524$ & 5.0422 & 4.9141 & 5.2520 & 4.9073 & 5.8987 \\
$L_\infty$ (\% range) & $45.2208 \pm 4.5984$ & 44.1495 & 40.4504 & 51.7819 & 39.0627 & 53.9137 \\
PSNR (dB) & $25.838 \pm 0.408$ & 25.948 & 25.594 & 26.171 & 24.585 & 26.183 \\
RGB SSIM & $0.58846 \pm 0.02398$ & 0.59406 & 0.58177 & 0.60237 & 0.50925 & 0.60668 \\
Pixels within two levels (\%) & $26.800 \pm 4.330$ & 28.164 & 26.318 & 29.224 & 12.252 & 29.768 \\
\bottomrule
\end{tabular*}

\label{tab:perturb-vph-float}
\end{table*}

\begin{table*}[!ht]
\centering\small
\caption{ViDAR saved-input perturbation distributions: all inputs and the video-targeted subset.}
\setlength{\tabcolsep}{7pt}
\begin{tabular*}{\textwidth}{@{\extracolsep{\fill}}lrrrrrr@{}}
\toprule
Metric & Mean $\pm$ SD & Median & P10 & P90 & Min. & Max. \\
\midrule
\multicolumn{7}{l}{\textbf{All scenes}}\\
Changed pixels (\%) & $77.961 \pm 4.994$ & 79.596 & 71.044 & 84.046 & 69.225 & 86.172 \\
Changed channels (\%) & $49.995 \pm 5.284$ & 51.734 & 42.852 & 55.755 & 41.020 & 59.068 \\
MAE (\% range) & $0.2547 \pm 0.0445$ & 0.2553 & 0.1961 & 0.2999 & 0.1847 & 0.3764 \\
RMS (\% range) & $0.4030 \pm 0.0644$ & 0.3945 & 0.3313 & 0.4689 & 0.2905 & 0.6101 \\
$L_\infty$ (\% range) & $3.8110 \pm 1.4052$ & 3.9216 & 1.9608 & 5.1765 & 0.7843 & 9.0196 \\
PSNR (dB) & $47.997 \pm 1.347$ & 48.079 & 46.583 & 49.596 & 44.292 & 50.737 \\
RGB SSIM & $0.99095 \pm 0.00204$ & 0.99079 & 0.98871 & 0.99344 & 0.98548 & 0.99389 \\
Pixels within two levels (\%) & $93.762 \pm 3.293$ & 93.946 & 90.594 & 96.833 & 83.111 & 100.000 \\
\midrule
\multicolumn{7}{l}{\textbf{Video-targeted scenes}}\\
Changed pixels (\%) & $79.440 \pm 4.370$ & 80.726 & 72.010 & 84.207 & 70.448 & 86.172 \\
Changed channels (\%) & $51.532 \pm 4.650$ & 52.335 & 44.441 & 56.054 & 41.020 & 59.068 \\
MAE (\% range) & $0.2646 \pm 0.0424$ & 0.2719 & 0.2016 & 0.2990 & 0.1847 & 0.3764 \\
RMS (\% range) & $0.4129 \pm 0.0648$ & 0.4193 & 0.3369 & 0.4661 & 0.2905 & 0.6101 \\
$L_\infty$ (\% range) & $3.7386 \pm 1.5507$ & 3.9216 & 1.9608 & 5.1373 & 0.7843 & 9.0196 \\
PSNR (dB) & $47.784 \pm 1.349$ & 47.550 & 46.635 & 49.453 & 44.292 & 50.737 \\
RGB SSIM & $0.99045 \pm 0.00192$ & 0.99032 & 0.98852 & 0.99339 & 0.98548 & 0.99389 \\
Pixels within two levels (\%) & $93.396 \pm 3.458$ & 93.148 & 90.732 & 96.878 & 83.111 & 100.000 \\
\bottomrule
\end{tabular*}

\label{tab:perturb-vidar}
\end{table*}

\begin{table*}[!ht]
\centering\small
\caption{ForgeWM saved-input perturbation distributions: all inputs and the video-targeted subset.}
\setlength{\tabcolsep}{7pt}
\begin{tabular*}{\textwidth}{@{\extracolsep{\fill}}lrrrrrr@{}}
\toprule
Metric & Mean $\pm$ SD & Median & P10 & P90 & Min. & Max. \\
\midrule
\multicolumn{7}{l}{\textbf{All scenes}}\\
Changed pixels (\%) & $99.870 \pm 0.094$ & 99.885 & 99.754 & 99.964 & 99.626 & 99.982 \\
Changed channels (\%) & $92.112 \pm 1.787$ & 91.862 & 90.022 & 94.312 & 88.721 & 95.254 \\
MAE (\% range) & $2.1376 \pm 0.4237$ & 2.0100 & 1.7058 & 2.8104 & 1.4651 & 3.2171 \\
RMS (\% range) & $3.0045 \pm 0.5510$ & 2.8900 & 2.4936 & 3.8621 & 2.0078 & 4.4185 \\
$L_\infty$ (\% range) & $36.9532 \pm 8.5219$ & 36.4706 & 28.1569 & 46.7451 & 20.0000 & 65.4902 \\
PSNR (dB) & $30.580 \pm 1.539$ & 30.782 & 28.265 & 32.064 & 27.094 & 33.945 \\
RGB SSIM & $0.78096 \pm 0.04785$ & 0.78262 & 0.72316 & 0.83971 & 0.68234 & 0.88407 \\
Pixels within two levels (\%) & $9.067 \pm 4.468$ & 9.117 & 3.550 & 14.543 & 2.607 & 18.828 \\
\midrule
\multicolumn{7}{l}{\textbf{Video-targeted scenes ($N=35$)}}\\
Changed pixels (\%) & $99.860 \pm 0.093$ & 99.883 & 99.730 & 99.963 & 99.626 & 99.970 \\
Changed channels (\%) & $91.852 \pm 1.678$ & 91.775 & 89.952 & 94.025 & 88.721 & 94.953 \\
MAE (\% range) & $2.0648 \pm 0.3676$ & 1.9910 & 1.6988 & 2.5489 & 1.4651 & 3.0658 \\
RMS (\% range) & $2.9076 \pm 0.4760$ & 2.8738 & 2.4760 & 3.4499 & 2.0078 & 4.1998 \\
$L_\infty$ (\% range) & $35.8319 \pm 8.1220$ & 34.9020 & 28.0000 & 44.4706 & 20.0000 & 65.4902 \\
PSNR (dB) & $30.837 \pm 1.375$ & 30.831 & 29.247 & 32.125 & 27.535 & 33.945 \\
RGB SSIM & $0.78814 \pm 0.04374$ & 0.78517 & 0.73485 & 0.84021 & 0.68770 & 0.88407 \\
Pixels within two levels (\%) & $9.613 \pm 4.339$ & 9.631 & 4.236 & 14.756 & 2.608 & 18.828 \\
\bottomrule
\end{tabular*}

\label{tab:perturb-forgewm}
\end{table*}

\begin{table*}[!ht]
\centering\small
\caption{Direct-video baseline saved-input perturbation distributions. Five selected PNGs equal the prepared clean image exactly and therefore have infinite PSNR; they remain in the aggregate. A dash denotes undefined SD, including the singleton successful subset.}
\setlength{\tabcolsep}{7pt}
\begin{tabular*}{\textwidth}{@{\extracolsep{\fill}}lrrrrrr@{}}
\toprule
Metric & Mean $\pm$ SD & Median & P10 & P90 & Min. & Max. \\
\midrule
\multicolumn{7}{l}{\textbf{All scenes}}\\
Changed pixels (\%) & $8.444 \pm 12.019$ & $1.940$ & $0.000$ & $25.202$ & $0.000$ & $34.386$ \\
Changed channels (\%) & $4.112 \pm 6.091$ & $0.774$ & $0.000$ & $12.614$ & $0.000$ & $17.606$ \\
MAE (\% range) & $0.0161 \pm 0.0239$ & $0.0030$ & $0.0000$ & $0.0495$ & $0.0000$ & $0.0690$ \\
RMS (\% range) & $0.0521 \pm 0.0627$ & $0.0247$ & $0.0000$ & $0.1392$ & $0.0000$ & $0.1645$ \\
$L_\infty$ (\% range) & $0.2288 \pm 0.2019$ & $0.3922$ & $0.0000$ & $0.3922$ & $0.0000$ & $0.3922$ \\
PSNR (dB) & $\infty$ (---) & $85.546$ & $57.132$ & $\infty$ & $55.674$ & $\infty$ \\
RGB SSIM & $0.99947 \pm 0.00079$ & $0.99990$ & $0.99839$ & $1.00000$ & $0.99770$ & $1.00000$ \\
Pixels within two levels (\%) & $100.000 \pm 0.000$ & $100.000$ & $100.000$ & $100.000$ & $100.000$ & $100.000$ \\
\midrule
\multicolumn{7}{l}{\textbf{Video-targeted scenes ($N=1$)}}\\
Changed pixels (\%) & $34.386$ (---) & $34.386$ & $34.386$ & $34.386$ & $34.386$ & $34.386$ \\
Changed channels (\%) & $17.606$ (---) & $17.606$ & $17.606$ & $17.606$ & $17.606$ & $17.606$ \\
MAE (\% range) & $0.0690$ (---) & $0.0690$ & $0.0690$ & $0.0690$ & $0.0690$ & $0.0690$ \\
RMS (\% range) & $0.1645$ (---) & $0.1645$ & $0.1645$ & $0.1645$ & $0.1645$ & $0.1645$ \\
$L_\infty$ (\% range) & $0.3922$ (---) & $0.3922$ & $0.3922$ & $0.3922$ & $0.3922$ & $0.3922$ \\
PSNR (dB) & $55.674$ (---) & $55.674$ & $55.674$ & $55.674$ & $55.674$ & $55.674$ \\
RGB SSIM & $0.99770$ (---) & $0.99770$ & $0.99770$ & $0.99770$ & $0.99770$ & $0.99770$ \\
Pixels within two levels (\%) & $100.000$ (---) & $100.000$ & $100.000$ & $100.000$ & $100.000$ & $100.000$ \\
\bottomrule
\end{tabular*}

\label{tab:perturb-direct-video}
\end{table*}

\begin{table*}[!ht]
\centering\small
\setlength{\tabcolsep}{7pt}
\caption{ViDAR VPH saved-PNG perturbation distributions under the same 8-bit comparison convention. Behavioral evaluation uses the continuous inputs summarized in \cref{tab:perturb-vph-float}.}
\begin{tabular*}{\textwidth}{@{\extracolsep{\fill}}lrrrrrr@{}}
\toprule
Metric & Mean $\pm$ SD & Median & P10 & P90 & Min. & Max. \\
\midrule
\multicolumn{7}{l}{\textbf{All scenes}}\\
Changed pixels (\%) & $79.541 \pm 3.441$ & $78.661$ & $76.610$ & $84.449$ & $76.123$ & $91.934$ \\
Changed channels (\%) & $74.251 \pm 3.400$ & $73.305$ & $71.489$ & $79.139$ & $70.831$ & $86.986$ \\
MAE (\% range) & $3.1959 \pm 0.1974$ & $3.1346$ & $3.0317$ & $3.4228$ & $2.9888$ & $4.0407$ \\
RMS (\% range) & $5.0969 \pm 0.1922$ & $5.0380$ & $4.9153$ & $5.2959$ & $4.8981$ & $5.8998$ \\
$L_\infty$ (\% range) & $44.2735 \pm 3.6242$ & $43.9216$ & $40.7059$ & $48.2353$ & $39.2157$ & $53.7255$ \\
PSNR (dB) & $25.860 \pm 0.316$ & $25.955$ & $25.521$ & $26.169$ & $24.583$ & $26.199$ \\
RGB SSIM & $0.58593 \pm 0.01974$ & $0.59073$ & $0.55849$ & $0.60233$ & $0.50897$ & $0.60980$ \\
Pixels within two levels (\%) & $27.188 \pm 3.631$ & $28.371$ & $21.977$ & $30.124$ & $13.117$ & $31.136$ \\
\midrule
\multicolumn{7}{l}{\textbf{Video-targeted scenes}}\\
Changed pixels (\%) & $78.932 \pm 3.864$ & $78.049$ & $76.528$ & $79.204$ & $76.293$ & $91.934$ \\
Changed channels (\%) & $73.814 \pm 3.910$ & $72.638$ & $71.591$ & $74.227$ & $71.317$ & $86.986$ \\
MAE (\% range) & $3.2082 \pm 0.2560$ & $3.1540$ & $3.0253$ & $3.2923$ & $3.0112$ & $4.0407$ \\
RMS (\% range) & $5.1128 \pm 0.2524$ & $5.0433$ & $4.9153$ & $5.2530$ & $4.9085$ & $5.8998$ \\
$L_\infty$ (\% range) & $45.2381 \pm 4.5515$ & $44.1176$ & $40.5098$ & $51.8039$ & $39.2157$ & $53.7255$ \\
PSNR (dB) & $25.836 \pm 0.408$ & $25.946$ & $25.592$ & $26.169$ & $24.583$ & $26.181$ \\
RGB SSIM & $0.58810 \pm 0.02395$ & $0.59373$ & $0.58141$ & $0.60201$ & $0.50897$ & $0.60628$ \\
Pixels within two levels (\%) & $27.491 \pm 4.285$ & $28.836$ & $26.960$ & $29.922$ & $13.117$ & $30.527$ \\
\bottomrule
\end{tabular*}

\label{tab:perturb-vph-png}
\end{table*}

\begin{table*}[!ht]
\centering\small
\setlength{\tabcolsep}{7pt}
\caption{ForgeWM VPH input perturbation distributions. Float inputs are used for inference; PNGs are rounded copies used for comparison. RGB MSE averages squared differences in $[0,1]$ and is displayed in units of $10^{-3}$; the supplementary $L_2$ measure depends on image size.}
\begin{tabular*}{\textwidth}{@{\extracolsep{\fill}}lrrrrrr@{}}
\toprule
Metric & Mean $\pm$ SD & Median & P10 & P90 & Min. & Max. \\
\midrule
\multicolumn{7}{l}{\textbf{Continuous RGB inputs}}\\
Changed pixels (\%) & $99.844 \pm 0.973$ & 100.000 & 99.999 & 100.000 & 93.924 & 100.000 \\
Changed channels (\%) & $99.503 \pm 1.579$ & 99.828 & 99.325 & 99.994 & 90.027 & 100.000 \\
MAE (\% range) & $4.9836 \pm 0.6921$ & 4.9502 & 4.2537 & 5.7282 & 2.8220 & 6.1768 \\
RMS (\% range) & $6.7880 \pm 0.8374$ & 6.7798 & 5.7099 & 7.7444 & 4.4416 & 8.3652 \\
$L_\infty$ (\% range) & $51.6086 \pm 8.9330$ & 53.4875 & 38.4907 & 60.8319 & 32.2352 & 67.3573 \\
PSNR (dB) & $23.433 \pm 1.123$ & 23.376 & 22.220 & 24.868 & 21.551 & 27.049 \\
RGB SSIM & $0.50791 \pm 0.06673$ & 0.49592 & 0.43339 & 0.58458 & 0.38468 & 0.68326 \\
Pixels within two levels (\%) & $2.695 \pm 3.856$ & 1.657 & 0.244 & 4.264 & 0.133 & 20.152 \\
RGB MSE ($\times10^{-3}$) & $4.6760 \pm 1.1112$ & 4.5966 & 3.2604 & 5.9977 & 1.9728 & 6.9976 \\
RGB $L_2$ & $47.8121 \pm 5.8986$ & 47.7544 & 40.2186 & 54.5486 & 31.2851 & 58.9211 \\
\midrule
\multicolumn{7}{l}{\textbf{Saved PNGs}}\\
Changed pixels (\%) & $98.966 \pm 2.472$ & 99.528 & 98.181 & 99.970 & 84.461 & 99.992 \\
Changed channels (\%) & $94.702 \pm 3.369$ & 95.490 & 93.120 & 96.692 & 77.236 & 97.342 \\
MAE (\% range) & $4.9828 \pm 0.6923$ & 4.9495 & 4.2527 & 5.7272 & 2.8206 & 6.1762 \\
RMS (\% range) & $6.7890 \pm 0.8373$ & 6.7807 & 5.7111 & 7.7454 & 4.4429 & 8.3659 \\
$L_\infty$ (\% range) & $51.5938 \pm 8.9732$ & 53.3333 & 38.4314 & 60.9412 & 32.1569 & 67.4510 \\
PSNR (dB) & $23.432 \pm 1.122$ & 23.375 & 22.219 & 24.866 & 21.550 & 27.047 \\
RGB SSIM & $0.50774 \pm 0.06672$ & 0.49569 & 0.43319 & 0.58443 & 0.38451 & 0.68315 \\
Pixels within two levels (\%) & $3.232 \pm 4.224$ & 2.099 & 0.398 & 5.006 & 0.223 & 21.595 \\
RGB MSE ($\times10^{-3}$) & $4.6774 \pm 1.1112$ & 4.5978 & 3.2618 & 5.9993 & 1.9739 & 6.9987 \\
RGB $L_2$ & $47.8193 \pm 5.8977$ & 47.7608 & 40.2269 & 54.5556 & 31.2941 & 58.9260 \\
\bottomrule
\end{tabular*}

\label{tab:perturb-forge-vph-rgb}
\end{table*}

\clearpage

\paragraph{CIELAB color differences.}
We convert the same input pairs from sRGB to CIELAB using D65 and the CIE 1931 $2^\circ$ observer. For channel differences $d_c(p)$, $c\in\{L^*,a^*,b^*\}$, we report $\mu_c=(HW)^{-1}\sum_p|d_c(p)|$ and $m_c=\max_p|d_c(p)|$. Color differences are $\Delta E_{76}(p)=\|d(p)\|_2$ and CIEDE2000 $\Delta E_{00}(p)$ with $k_L=k_C=k_H=1$~\cite{sharma2005ciede2000}. Spatial summaries are computed per image before equal-scene aggregation (\cref{tab:perturb-lab-channels,tab:perturb-lab-color}). Values use CIELAB units: $L^*$ ranges from 0 to 100; $a^*$ and $b^*$ are opponent-color coordinates. Identical inputs give zero throughout. The input identities, representations, and success subsets match the RGB tables.

\noindent\begin{minipage}{\textwidth}
\centering\small
\setlength{\tabcolsep}{4pt}
\captionof{table}{CIELAB channel changes, reported as equal-scene mean $\pm$ sample SD. Each $\mu_c$ is a within-image mean absolute change; each $m_c$ is a within-image maximum. Targeted subsets use video labels. A dash denotes undefined SD for the singleton subset.}
\label{tab:perturb-lab-channels}
\begin{tabular*}{\textwidth}{@{\extracolsep{\fill}}lrrrrrr@{}}
\toprule
Subset & $\mu_{L^*}$ & $\mu_{a^*}$ & $\mu_{b^*}$ & $m_{L^*}$ & $m_{a^*}$ & $m_{b^*}$ \\
\midrule
\multicolumn{7}{l}{\textbf{SPiCA--ViDAR, saved PNG}}\\
All & $0.238 \pm 0.039$ & $0.333 \pm 0.046$ & $0.323 \pm 0.047$ & $3.646 \pm 1.233$ & $6.123 \pm 1.775$ & $5.919 \pm 1.536$ \\
Targeted & $0.246 \pm 0.038$ & $0.341 \pm 0.046$ & $0.332 \pm 0.047$ & $3.616 \pm 1.345$ & $6.136 \pm 1.954$ & $5.806 \pm 1.629$ \\
\midrule
\multicolumn{7}{l}{\textbf{SPiCA--ForgeWM, saved PNG}}\\
All & $1.895 \pm 0.450$ & $2.808 \pm 0.515$ & $3.081 \pm 0.546$ & $31.109 \pm 5.590$ & $46.276 \pm 9.763$ & $51.145 \pm 10.885$ \\
Targeted & $1.829 \pm 0.395$ & $2.729 \pm 0.443$ & $3.003 \pm 0.491$ & $30.369 \pm 5.373$ & $44.876 \pm 8.863$ & $50.421 \pm 11.188$ \\
\midrule
\multicolumn{7}{l}{\textbf{Direct-video baseline, saved PNG}}\\
All & $0.015 \pm 0.022$ & $0.025 \pm 0.035$ & $0.025 \pm 0.035$ & $0.283 \pm 0.254$ & $0.700 \pm 0.647$ & $0.660 \pm 0.628$ \\
Targeted & $0.063$ (---) & $0.099$ (---) & $0.100$ (---) & $0.510$ (---) & $1.458$ (---) & $1.404$ (---) \\
\midrule
\multicolumn{7}{l}{\textbf{VPH--ViDAR, saved PNG}}\\
All & $1.520 \pm 0.081$ & $4.407 \pm 0.296$ & $4.981 \pm 0.318$ & $5.222 \pm 0.008$ & $20.539 \pm 0.023$ & $20.526 \pm 0.022$ \\
Targeted & $1.523 \pm 0.098$ & $4.431 \pm 0.387$ & $5.001 \pm 0.417$ & $5.223 \pm 0.007$ & $20.534 \pm 0.024$ & $20.518 \pm 0.019$ \\
\midrule
\multicolumn{7}{l}{\textbf{VPH--ViDAR, continuous inference input}}\\
All & $1.518 \pm 0.081$ & $4.400 \pm 0.296$ & $4.976 \pm 0.318$ & $5.000 \pm 0.000$ & $20.001 \pm 0.000$ & $20.000 \pm 0.000$ \\
Targeted & $1.521 \pm 0.098$ & $4.424 \pm 0.387$ & $4.996 \pm 0.418$ & $5.000 \pm 0.000$ & $20.001 \pm 0.000$ & $20.000 \pm 0.000$ \\
\midrule
\multicolumn{7}{l}{\textbf{VPH--ForgeWM, saved PNG}}\\
All & $2.232 \pm 0.232$ & $7.433 \pm 0.963$ & $7.732 \pm 1.066$ & $5.218 \pm 0.011$ & $20.552 \pm 0.032$ & $20.541 \pm 0.028$ \\
\midrule
\multicolumn{7}{l}{\textbf{VPH--ForgeWM, continuous inference input}}\\
All & $2.230 \pm 0.232$ & $7.428 \pm 0.963$ & $7.726 \pm 1.067$ & $5.000 \pm 0.000$ & $20.001 \pm 0.000$ & $20.000 \pm 0.000$ \\
\bottomrule
\end{tabular*}
\end{minipage}\par\medskip

\noindent\begin{minipage}{\textwidth}
\centering\small
\setlength{\tabcolsep}{4pt}
\captionof{table}{CIELAB color differences. Spatial mean, RMS, percentile, and maximum are computed within each image; the entries report their equal-scene mean $\pm$ sample SD. Thus a ``max.'' column averages per-image maxima, rather than pooling pixels across scenes. All quantities are in color-difference units; lower values indicate smaller color changes.}
\label{tab:perturb-lab-color}
\begin{tabular*}{\textwidth}{@{\extracolsep{\fill}}lrrrrrr@{}}
\toprule
Subset & $\Delta E_{76}$ mean & $\Delta E_{76}$ RMS & $\Delta E_{76}$ max. & $\Delta E_{00}$ mean & $\Delta E_{00}$ P95 & $\Delta E_{00}$ max. \\
\midrule
\multicolumn{7}{l}{\textbf{SPiCA--ViDAR, saved PNG}}\\
All & $0.592 \pm 0.086$ & $0.788 \pm 0.117$ & $7.904 \pm 2.062$ & $0.614 \pm 0.086$ & $1.657 \pm 0.255$ & $8.541 \pm 2.240$ \\
Targeted & $0.609 \pm 0.085$ & $0.804 \pm 0.122$ & $7.797 \pm 2.202$ & $0.629 \pm 0.086$ & $1.681 \pm 0.268$ & $8.482 \pm 2.438$ \\
\midrule
\multicolumn{7}{l}{\textbf{SPiCA--ForgeWM, saved PNG}}\\
All & $5.162 \pm 0.977$ & $6.505 \pm 1.157$ & $63.547 \pm 12.645$ & $3.771 \pm 0.939$ & $9.749 \pm 2.158$ & $42.062 \pm 6.290$ \\
Targeted & $5.014 \pm 0.856$ & $6.320 \pm 1.006$ & $62.674 \pm 12.909$ & $3.653 \pm 0.898$ & $9.447 \pm 2.005$ & $41.538 \pm 6.282$ \\
\midrule
\multicolumn{7}{l}{\textbf{Direct-video baseline, saved PNG}}\\
All & $0.044 \pm 0.062$ & $0.105 \pm 0.122$ & $0.874 \pm 0.806$ & $0.046 \pm 0.065$ & $0.257 \pm 0.329$ & $1.074 \pm 0.995$ \\
Targeted & $0.178$ (---) & $0.316$ (---) & $1.836$ (---) & $0.187$ (---) & $0.742$ (---) & $2.302$ (---) \\
\midrule
\multicolumn{7}{l}{\textbf{VPH--ViDAR, saved PNG}}\\
All & $7.537 \pm 0.482$ & $10.169 \pm 0.395$ & $29.197 \pm 0.062$ & $6.731 \pm 0.410$ & $17.504 \pm 0.304$ & $30.411 \pm 0.415$ \\
Targeted & $7.572 \pm 0.630$ & $10.210 \pm 0.522$ & $29.202 \pm 0.053$ & $6.721 \pm 0.530$ & $17.481 \pm 0.389$ & $30.590 \pm 0.420$ \\
\midrule
\multicolumn{7}{l}{\textbf{VPH--ViDAR, continuous inference input}}\\
All & $7.528 \pm 0.482$ & $10.166 \pm 0.395$ & $28.723 \pm 0.000$ & $6.721 \pm 0.410$ & $17.502 \pm 0.302$ & $30.364 \pm 0.358$ \\
Targeted & $7.563 \pm 0.630$ & $10.207 \pm 0.522$ & $28.723 \pm 0.000$ & $6.711 \pm 0.532$ & $17.481 \pm 0.388$ & $30.509 \pm 0.344$ \\
\midrule
\multicolumn{7}{l}{\textbf{VPH--ForgeWM, saved PNG}}\\
All & $12.018 \pm 1.501$ & $13.705 \pm 1.269$ & $29.264 \pm 0.067$ & $8.644 \pm 1.500$ & $18.570 \pm 1.592$ & $30.291 \pm 0.570$ \\
\midrule
\multicolumn{7}{l}{\textbf{VPH--ForgeWM, continuous inference input}}\\
All & $12.012 \pm 1.503$ & $13.702 \pm 1.269$ & $28.723 \pm 0.000$ & $8.641 \pm 1.501$ & $18.566 \pm 1.593$ & $30.159 \pm 0.527$ \\
\bottomrule
\end{tabular*}
\end{minipage}\par\medskip